\documentclass[10pt,twocolumn,letterpaper]{article}

\usepackage[pagenumbers]{cvpr} % To force page numbers, e.g. for an arXiv version

\usepackage{bm}
\makeatletter
\DeclareRobustCommand\onedot{\futurelet\@let@token\@onedot}
\def\@onedot{\ifx\@let@token.\else.\null\fi\xspace}
 
\def\ie{\emph{i.e}\onedot}

\def\method{\emph{R2M}}
\renewcommand{\paragraph}{%
	\@startsection{paragraph}{4}{\z@}%
	{0.1em \@plus 0.5ex \@minus 0.2ex}{-1em}%
	{\normalsize\bf}%
}
\newcommand\rurl[1]{%
  \href{https://#1}{\nolinkurl{#1}}%
}
\definecolor{LightRed}{rgb}{0.96,0.92,0.92}

\definecolor{LightRed}{rgb}{0.96,0.92,0.92}
\definecolor{LightYellow}{RGB}{255,250,230}
\usepackage{amsmath}
\usepackage{mathtools}
\usepackage{amssymb}
\usepackage[table]{xcolor}
\usepackage{array}
\usepackage{multirow}
\usepackage{cuted}
\usepackage{makecell}
\usepackage{fontawesome5}
\usepackage{algorithm}
\usepackage{enumitem}

\definecolor{cvprblue}{rgb}{0.21,0.49,0.74}
\usepackage[pagebackref,breaklinks,colorlinks,allcolors=cvprblue]{hyperref}

\usepackage[capitalize]{cleveref}
\definecolor{cvprblue}{rgb}{0.21,0.49,0.74}
\usepackage[pagebackref,breaklinks,colorlinks,allcolors=cvprblue]{hyperref}

\def\confName{CVPR}
\def\confYear{2027}

\title{Rotate to Merge: Uncovering and Resolving Subspace Conflicts\\in Model Merging}

\author{
    Xiaorui Zhao$^{1}$ \quad
    Jian-Fang Hu$^{1}$ \quad
    Wei-Hong Li$^{2}$\\[4pt]
    $^{1}$Sun Yat-sen University\\
    $^{2}$University of Bristol
}

\author{
Xiaorui Zhao$^{\clubsuit}$ \quad 
Jian-Fang Hu$^{\clubsuit, \dagger}$ \quad 
Wei-Hong Li$^{\spadesuit, \dagger}$\\\
$^{\clubsuit}$Sun Yat-Sen University\quad
$^{\spadesuit}$University of Bristol\\
$^{\dagger}$Co-corresponding authors \\
\faGithub~\href{https://github.com/WeihongLi-ac/R2M}{\normalfont github.com/WeihongLi\-ac/R2M}
\vspace*{-42pt}
}

\begin{document}
\maketitle
\begin{strip}
    % \vspace{-1cm}
    \centering
    \begin{minipage}{0.99\linewidth}
        \centering
        \includegraphics[width=1\textwidth]{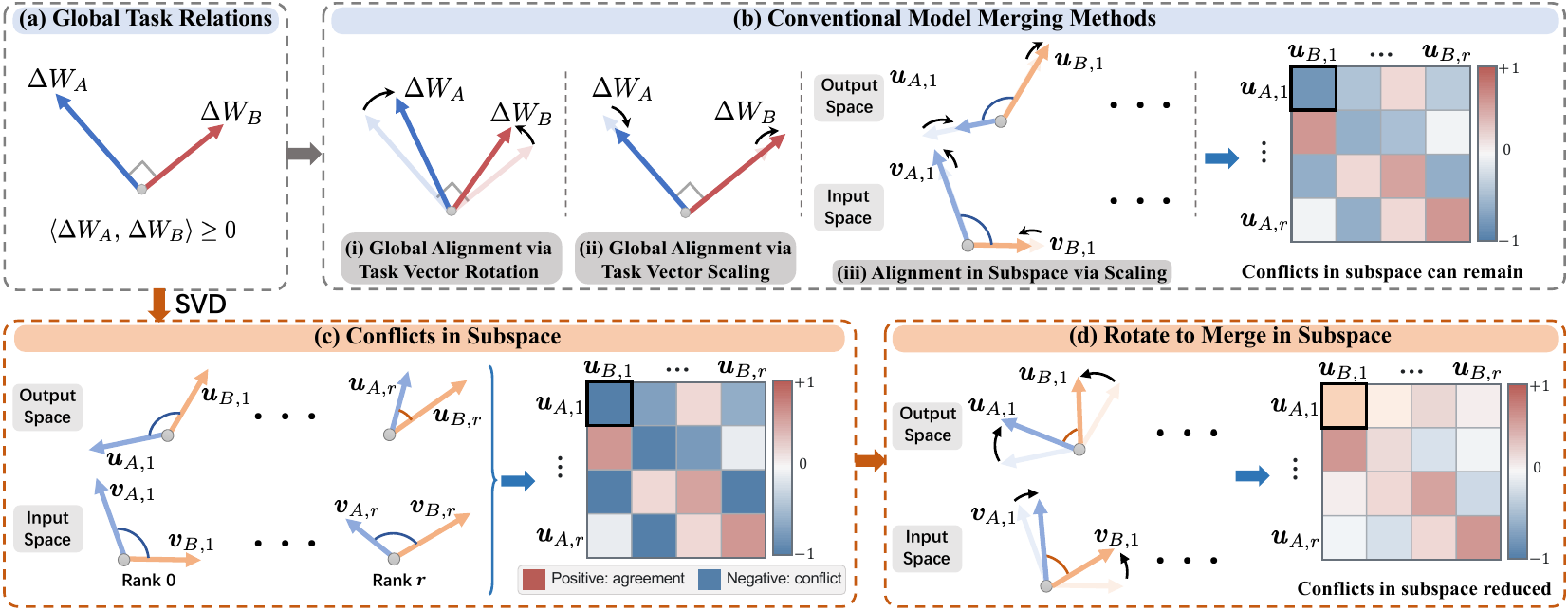}
    \end{minipage}
    \vspace{-0.3cm}
    \captionsetup{hypcap=false}
    \captionof{figure}{\textbf{Standard model merging versus our Rotate to Merge (\method).} Nonnegative global alignment on complete task vectors (a) can conceal conflicting component interactions (c), as reinforcing (red) and conflicting (blue) contributions offset under singular value weighted aggregation. These conflicts can persist after whole-update alignment or component rescaling (b). \method~jointly optimizes orthogonal rotations of singular directions to reduce conflicts while preserving within-task orthonormality (d).
    }
    \vspace{-0.1cm}
    \label{fig:r2minsubspace}
\end{strip}
\begin{abstract}

% Model merging aims to integrate multiple task-specific models into a single model, yet effectively combining their task updates remains challenging due to task interference. Existing approaches typically assess task compatibility through global alignment, implicitly treating it as an indicator of update compatibility. However, global alignment can obscure fine-grained conflicts among task-specific subspaces, as it aggregates interactions across individual singular directions, allowing beneficial and detrimental interactions to cancel each other out. Consequently, updates with seemingly favorable global alignment may still exhibit detrimental local subspace interactions. In this work, we uncover these hidden conflicts by examining task-update interactions at the subspace level. To resolve them, we propose Global Consensus-guided Subspace Coordination (GCSC), which leverages global consensus to guide orthogonal rotations of task-specific subspaces, coordinating local interactions to mitigate detrimental conflicts while preserving beneficial ones. We further incorporate singular value redistribution to improve the integration of task-specific information. Extensive experiments on [benchmarks] demonstrate that GCSC consistently outperforms existing model merging approaches, achieving [key quantitative results].

Model merging integrates task-specific models by combining their parameter updates, but cross-task interference can degrade the merged model. Alignment between complete task vectors provides only an aggregate measure of compatibility: positive and negative interactions between individual singular components can offset one another, concealing local conflicts even when overall alignment is favorable. 
In this work, we propose \textit{Rotate to Merge} (\method) which mitigates these conflicts by coordinating interactions between singular components before merging. Specifically, \method~jointly learns orthogonal rotations of the left and right singular vectors under a singular value weighted alignment objective. This objective explicitly encourages pairwise directional agreement on both the input and output sides, with component magnitudes determining the contribution of each interaction. We optimize these rotations on the orthogonal manifold, maintaining within-task orthonormality throughout optimization. We further introduce energy-aware aggregation to balance task contributions by reducing the relative influence of high-magnitude updates.
Extensive experimental results demonstrate that \method~obtains new state-of-the-art performance in two benchmarks across different number of tasks and model architectures.
% zxr：填入了两个benchmark
\end{abstract}    
\section{Introduction}
\label{sec:intro}
Large pretrained models~\cite{radford2021learning,simeoni2025dinov3,he2022masked} provide a common starting point for adapting to diverse downstream tasks. This flexibility creates a practical trade-off. Maintaining a separate finetuned model for every task increases storage and deployment overhead, while joint multi-task learning~\cite{caruana1997multitask} requires coordinating training data and optimization across all participating tasks. Incorporating new tasks can introduce further training costs and data access requirements. \emph{Model merging} offers an alternative by combining independently finetuned models through their parameter updates, without jointly retraining on the original task datasets. However, independently learned updates can interfere when combined, degrading the resulting merged multi-task model~\cite{ties_merging,tsvm}.

Existing model merging approaches~\cite{pmlr-v162-wortsman22a,task_arithmetic,ties_merging} aim to reduce task interference while retaining individually learned capabilities. Since task vectors modify the same pretrained parameters, their changes can reinforce or counteract one another when combined. Alignment aims to reduce cancellation of useful changes, making their contributions more compatible during merging. Previous methods seek to reduce interference through parameter selection and weighting~\cite{dare,ties_merging,matena2022merging}, or by exploiting task-vector geometry. KnOTS~\cite{KnOTS-TIES} constructs a shared SVD representation, TSV-Merge~\cite{tsvm} decorrelates singular directions, and SCORE~\cite{chaves2026bridging} and DC-Merge~\cite{dcmerge} filter contributions in shared bases. However, decorrelation can suppress reinforcing interactions, while masking can trade reconstruction fidelity for directional preservation. These trade-offs motivate examining how individual directions interact, beyond the similarity between complete task vectors.

In this work, we show that global alignment can conceal opposing interactions between singular components~\cref{fig:r2minsubspace} (a,c). Here, \emph{global alignment} refers to the Frobenius inner product or cosine similarity between complete task vectors. Decomposing each task vector into rank-one singular components reveals that their overall alignment aggregates interactions between individual directions~\cite{dcmerge}.
Positive and negative interactions can coexist within the same task pair and offset one another in the aggregate, producing favorable overall alignment despite opposing local interactions~\cref{fig:r2minsubspace} (a,c). 
Such local opposition may partially cancel useful task-specific changes when the vectors are merged. These local conflicts can persist after whole-vector rotation, whole-vector scaling, or subspace scaling~\cref{fig:r2minsubspace}(b).
This observation motivates us to examine these interactions explicitly and coordinate the singular directions of task vectors before merging.

To achieve this, we propose \textbf{Rotate to Merge (\method)}, a framework for mitigating subspace conflicts through task-specific directional coordination~\cref{fig:r2minsubspace} (d).
\method~jointly learns orthogonal rotations of the left and right singular vectors of each task vector under a singular value weighted pairwise alignment objective. 
The objective augments whole-vector alignment with explicit agreement between input singular directions and between output singular directions across tasks, weighted by their singular values.
We reformulate this objective using an equivalent \emph{global consensus} formulation based on sums of the rotated updates and their weighted singular directions across tasks.
These aggregate quantities coordinate all task-specific rotations without repeatedly evaluating every task pair.
During optimization, orthogonality-preserving Riemannian updates maintain within-task orthonormality, while periodic consensus refreshes incorporate the evolving rotated updates.
Although these rotations preserve the singular spectrum and Frobenius norm of each task vector, they can change its action on model features. We therefore seek a balance between reducing cross-task interference and retaining task-specific capabilities, and assess the resulting trade-off through downstream task performance. Since magnitude differences remain after rotation, we further introduce energy-aware aggregation, using normalized, norm-dependent coefficients to balance task contributions and reduce the relative influence of high-magnitude task vectors.

We conduct extensive experiments on vision-language and vision model merging benchmarks in the Low-Rank Adaptation (LoRA)~\cite{hu2022lora} setting~\cite{zeng2026robustmerge,dcmerge}. Our evaluation covers different model architectures and varying number of merged tasks, with comparisons against existing model merging methods. The results demonstrate that \method~ achieves state-of-the-art performance across these settings. Ablation studies further analyze the contributions of its key components to the merged model's performance.

Our contributions are summarized as follows:
\begin{itemize}
    \item We show that global alignment can conceal subspace conflicts: positive and negative interactions between singular components can offset one another, yielding favorable overall alignment despite opposing local interactions. This reveals a limitation of assessing task compatibility through aggregate similarity alone.

    \item We propose \textbf{Rotate to Merge (\method)}, which jointly optimizes orthogonal rotations of task-specific left and right singular vectors under a singular-value-weighted pairwise alignment objective. An equivalent global consensus formulation supports orthogonality-preserving optimization with periodic consensus refreshes, while energy-aware aggregation balances task-level contributions.

    \item We conduct extensive experiments on vision-language and vision model merging benchmarks in the LoRA setting. Results demonstrate that \method~achieves state-of-the-art performance across different backbones and varying numbers of merged tasks, while ablation studies evaluate the contributions of its key components.
\end{itemize}

\section{Related work}
\label{sec:related work}

\paragraph{Model merging.}

Model merging~\cite{yang2026modelmerging,li2026deep,stoica2024zipit,pmlr-v162-wortsman22a,task_arithmetic} combines separately trained models in parameter space to obtain a single model. 
For models adapted from a shared initialization, Model Soups~\cite{pmlr-v162-wortsman22a} averages fine-tuned weights, while Task Arithmetic (TA)~\cite{task_arithmetic} defines task vectors as the parameter difference between finetuned and pretrained models and combines them arithmetically. 
TIES-Merging~\cite{ties_merging} trims small updates and resolves parameter level sign conflicts before aggregation. 
DARE~\cite{dare} randomly drops update entries and rescales those retained.
PCB-Merging~\cite{pcb_merging} scores parameters using within-task importance and cross-task similarity, then prunes and rescales their contribution.
For LoRA adaptations, RobustMerge~\cite{zeng2026robustmerge} seeks to stabilize task-specific singular directions through magnitude pruning of LoRA factors, complementary parameter scaling, and cross-task normalization.

Other methods explicitly manipulate the singular components or subspaces of task vectors. KnOTS~\cite{KnOTS-TIES} uses a joint SVD to align task vectors in a shared representation space before applying existing merging rules. TSV-Merge~\cite{tsvm} compresses task vectors and whitens their singular vectors to reduce interference. Iso-CTS~\cite{isocts} combines dominant common directions with task-specific directions extracted from residual updates and applies isotropic scaling. SCORE~\cite{chaves2026bridging} addresses subspace conflicts under domain shifts by projecting updates into shared orthogonal bases and selectively trimming off-diagonal outliers. DC-Merge~\cite{dcmerge} smooths singular spectra and merges updates within a shared orthogonal cover space to preserve directional consistency. ESM~\cite{esm} identifies essential subspaces through PCA of update-induced feature shifts measured on unlabeled proxy inputs, then combines subspace projection with polarized scaling across tasks, dimensions, and layers.

Unlike these works, our method directly optimizes cross-task directional agreement by jointly learning task-specific orthogonal rotations of the left and right singular vectors under a singular-value-weighted pairwise alignment objective. The rotations are coupled through an equivalent global consensus formulation and preserve within-task orthonormality without imposing cross-task orthogonality. Energy-aware aggregation further balances task contributions

\paragraph{Task Conflicts in Multi-task Learning.} Another line of work that related to us is managing task conflicts during multi-task learning (MTL)~\cite{caruana1997multitask}. MTL aims to jointly learn a single network for multiple desired tasks. 
Recent research on multi-task learning can be broadly divided into two categories~\cite{vandenhende2021multi,ruder2017overview}. 
The first line of work aims at addressing the interference across tasks via optimization strategies: estimating loss weights dynamically~\citep{kendall2018multi,liu2019end,guo2018dynamic,chen2018gradnorm,lin2019pareto,sener2018multi,liu2021towards}, mitigating conflicts between gradient conflicts~\cite{yu2020gradient,liu2021conflict,chen2020just,chennupati2019multinet++,suteu2019regularizing}, or aligning features with single-task models~\citep{li2020knowledge,li2022universal}. The second group aims at designing network architectures~\citep{kokkinos2017ubernet,ruder2019latent,vandenhende2019branched,bragman2019stochastic,strezoski2019many,xu2018pad,zhang2019pattern,bruggemann2021exploring,bilen2016integrated,zhang2018joint,li2023multi,wang20263d} that better share information across tasks. These approaches coordinate task interactions during joint training. Our work addresses a related integration problem after task-specific models have been learned independently. Rather than coordinating losses or gradients during training, we optimize interactions between their learned parameter updates at the merging stage, seeking cross-task agreement while retaining task-specific capabilities.

% backgroud and motivation
\section{Background and motivation}
\label{sec:Background and motivation}

\par\noindent\textbf{Task vectors and model merging.}
Given a pretrained model with parameters \(W_0\) and a set of fine-tuned models \(\{W_i\}_{i=1}^{T}\) obtained from distinct tasks, the task vector \(i\)  is defined as
\(\Delta W_i = W_i - W_0\)~\citep{task_arithmetic}. In this paper, we focus on LoRA paradigm, which parameterizes explicitly each task vector using two low-rank matrices \(\Delta W_i^{\mathrm{}} = B_i A_i\), where \(A_i \in \mathbb{R}^{r \times d_{\mathrm{in}}}\), \(B_i \in \mathbb{R}^{d_{\mathrm{out}} \times r}\), and \(r \ll \min(d_{\mathrm{in}}, d_{\mathrm{out}})\)~\citep{hu2022lora}.

Model merging aims to combine a collection of fine-tuned models with distinct
task-specific capabilities into a new model \(W_{\mathrm{merge}}=W_0+\lambda\sum_{i=1}^{T}\Phi(\Delta W_i)\), without additional training, while preserving multi-task ability, where \(\Phi(\cdot)\) stands for the merging algorithm.

\par\noindent\textbf{Rank-one matrices decomposition.} Denote \(r=\operatorname{rank}(\Delta W)\), the singular value decomposition of \(\Delta W\) is given by
\(\Delta W=U\Sigma V^{\top}\), where 
\(U=[u_1,\ldots,u_r]\in\mathbb{R}^{d_{\mathrm{out}}\times r}\) and
\(V=[v_1,\ldots,v_r]\in\mathbb{R}^{d_{\mathrm{in}}\times r}\) are orthonormal left and right singular
vectors. The diagonal matrix
\(\Sigma=\operatorname{diag}(\boldsymbol{\sigma})\) contains
the singular values
\(\boldsymbol{\sigma}=[\sigma_1,\ldots,\sigma_r]^{\top}\)
in descending order. Equivalently, \(\Delta W\) admits the following rank-one decomposition:
\( \Delta W=\sum_{i=1}^{r}\sigma_i u_i v_i^{\top},\)
where each rank-one component maps the input direction \(v_i\) to the corresponding output direction \(u_i\), scaled by \(\sigma_i\).

\par\noindent\textbf{Global interaction between task vectors.} Prior work~\cite{task_arithmetic,KnOTS-TIES} measure the global interaction between task vectors via global similarity between two normalized task vectors \(\Delta W_s\) and \(\Delta W_t\), which can be formulated by their Frobenius inner product:
\begin{equation}
\operatorname{Conflict}(\Delta W_s,\Delta W_t)
=
\left\langle
U_s\Sigma_sV_s^{\top},
U_t\Sigma_tV_t^{\top}
\right\rangle_F.
\label{conflictGlobal}
\end{equation}
The resulting conflict score can be either positive or negative, indicating the overall alignment or opposition between the two task vectors, respectively. In particular, a negative score indicates an overall conflict between the tasks, which may lead to destructive interference during model merging. Therefore, suppressing such negative interactions is important for mitigating task conflicts and preserving task-specific capabilities during merging.

%method
\section{Our Method}\label{sec:Method}
In this section, we first uncover fine-grained subspace conflicts overlooked by global interaction measures through rank-one interaction analysis. We then introduce Rotate to Merge (R2M), which jointly optimizes task-specific orthogonal rotations of the left and right singular-vector bases to coordinate cross-task interactions in \cref{sec:rotation_optimization} and further balances contributions across tasks via Energy-Aware Model Merging in \cref{sec:merged_model} for model merging.

\paragraph{Understanding Task Conflicts in Subspaces.}
The global conflict in Eq. (\ref{conflictGlobal}) summarizes the net interaction between two task vectors but does not reveal the individual contributions from their underlying rank-one components. In particular, reinforcing and conflicting pairwise interactions may coexist and partially cancel each other in the aggregate. To expose these fine-grained interactions, we expand the task vectors into their rank-one components and express the global interaction as sum of pairwise interactions:
\begin{equation}
\resizebox{0.9\columnwidth}{!}{$\displaystyle
\begin{aligned}
\operatorname{Conflict}(\Delta W_s,\Delta W_t)
&=
\sum_{i=1}^{r_s}\sum_{j=1}^{r_t}
\sigma_{s,i}\sigma_{t,j}
(u_{s,i}^{\top}u_{t,j})
(v_{s,i}^{\top}v_{t,j}) \\
&=
\boldsymbol{\sigma}_t^{\top}
\bigl[(U_t^{\top}U_s)\odot(V_t^{\top}V_s)\bigr]
\boldsymbol{\sigma}_s .
\end{aligned}
$}
\label{eq:task_conflict}
\end{equation}
This formulation reveals that cross-task conflicts are jointly determined by the alignments between their corresponding output and input singular directions, measured by $u_{s,i}^{\top}u_{t,j}
$ and $v_{s,i}^{\top}v_{t,j}$, respectively. 
Specifically, each pair of rank-one components contributes a weighted interaction determined by the product of these two alignments, scaled by the corresponding singular values. A positive interaction indicates reinforcement, whereas a negative interaction indicates conflict. A zero interaction indicates no interaction under this measure, occurring when either the input or output directions are orthogonal. We refer to negative pairwise interactions between rank-one components as \textbf{subspace conflicts}.

\begin{figure}[t!]
    \centering
    \includegraphics[width=0.47\textwidth]{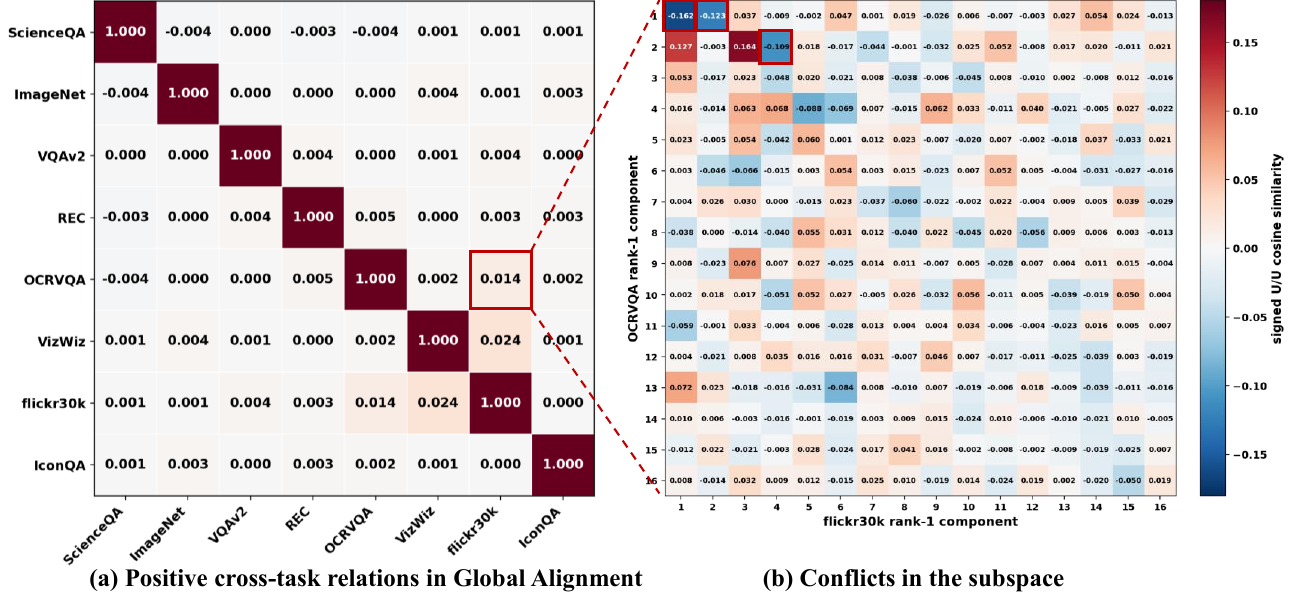}
    % \fbox{\rule{0pt}{5cm}\rule{0.95\textwidth}{0pt}}
    \vspace{-0.3cm}
    \caption{\textbf{Global alignment can conceal subspace conflicts.} We analyze LoRA task vectors from LLaVA on MM-Merge-Bench~\cite{zeng2026robustmerge}, using the attention value projection (\texttt{v\_proj}) in layer~0. (a) Depicts the pairwise whole-update similarities across tasks. (b) shows the rank-one component interactions between OCRVQA and flickr30k exhibit both reinforcement (red) and conflict (blue), despite their positive overall alignment in (a).
    }
    \label{fig:conflicts}
\end{figure}
These heterogeneous interactions are aggregated into a single global score~\cref{fig:conflicts} (a), where positive and negative contributions may partially cancel each other out. Consequently, a near-zero global interaction does not necessarily imply an absence of significant pairwise interactions between task subspaces~\cref{fig:conflicts} (b). To address this limitation, we propose \textbf{Rotate to Merge (\method)}, which jointly learns task-specific orthogonal rotations to mitigate subspace conflicts and incorporates energy-aware aggregation to balance task contributions.

\subsection{Subspace Rotation for Conflict Mitigation}
\label{sec:rotation_optimization}

\paragraph{Orthogonal Subspace Rotation.}
To regulate cross-task interactions, we introduce learnable orthogonal transformations for the input and output subspaces of each task. Specifically, for task (s), we parameterize the transformations using two orthogonal matrices, $P_s\in\mathbb{R}^{d_{\mathrm{out}}\times d_{\mathrm{out}}}$ and $Q_s\in\mathbb{R}^{d_{\mathrm{in}}\times d_{\mathrm{in}}}$, both initialized to identity matrices. The transformed singular-vector bases are given by
\begin{equation}
\begin{gathered}
\widetilde U_s=P_sU_s,\qquad
\widetilde V_s=Q_sV_s,
\end{gathered}
\label{eq:rotate_matrices}
\end{equation}
where $P_s^\top P_s=I, Q_s^\top Q_s=I$. These orthogonal transformations preserve the within-task orthonormality of the singular vectors. We optimize $P_s$ and $Q_s$ to reduce conflicting cross-task interactions while preserving and promoting beneficial alignment between task subspaces.

% zxr:修改
\paragraph{Rotation-aware Cross-task Alignment.}
By incorporating the rotated singular-vector bases into the global interaction formulation, we derive the following expression for the interaction between two rotated task vectors:
\begin{equation}
\begin{aligned}
&\left\langle {\Delta W}_s,{\Delta W}_t \right\rangle_F
=
\boldsymbol{\sigma}_t^\top
\left[
(\widetilde U_t^\top \widetilde U_s)
\odot
(\widetilde V_t^\top \widetilde V_s)
\right]
\boldsymbol{\sigma}_s.
\end{aligned}
\label{eq:rotated_task_interaction}
\end{equation}
This formulation shows that cross-task interactions are jointly determined by the relative rotations of the input and output subspaces. By optimizing these rotations, R2M aims to suppress conflicting interactions while promoting beneficial alignment between task subspaces.

To jointly coordinate the subspaces of all $T$ tasks, we optimize the task-specific rotations by maximizing their aggregate pairwise alignment.  Specifically, directly maximizing the product of input- and output-direction similarities is ambiguous, as it can assign equally high scores to both positively aligned and jointly negatively aligned directions. To resolve this ambiguity, we shift the subspace similarities from $[-1,1]$ to $[0,2]$ by adding one, ensuring that the resulting objective favors increasing alignments in both spaces. The resulting objective is formulated as
\begin{equation}
\resizebox{0.90\columnwidth}{!}{$
\displaystyle
\begin{gathered}
\max_{\{P_s,Q_s\}}
\sum_{s<t}
\boldsymbol{\sigma}_t^\top
\Big[
(\widetilde U_t^\top\widetilde U_s+\mathbf{1})
\odot
(\widetilde V_t^\top\widetilde V_s+\mathbf{1})
\Big]
\boldsymbol{\sigma}_s,
\\[-2pt]
\text{s.t.}\quad
P_s^\top P_s=I,\quad
Q_s^\top Q_s=I,\quad
\forall s,t\in[1,2,\ldots,T].
\end{gathered}
$}
\label{eq:joint_alignment_objective}
\end{equation}
The objective considers all $\binom{T}{2}$ task pairs, jointly coupling their rotations. Unlike global alignment approaches that assess compatibility through the aggregated similarity between reconstructed task vectors, R2M explicitly evaluates pairwise interactions between the rotated singular directions before aggregating them into the optimization objective. This enables R2M to retain the fine-grained interaction structure rather than relying solely on a single global alignment score. Furthermore, each pairwise interaction is weighted by the product of the corresponding singular values, $\boldsymbol{\sigma}_t\boldsymbol{\sigma}_s^\top$, allowing R2M to prioritize interactions involving more significant rank-one components.

\paragraph{Optimization on the Orthogonal Manifold.} 
To avoid the quadratic cost of pairwise interactions, we reformulate Eq.~\eqref{eq:joint_alignment_objective} into an equivalent global consensus objective:
\begin{equation}
\resizebox{0.9\columnwidth}{!}{$\displaystyle
\max_{\{P_s,Q_s\}_{s=1}^{T}}
\frac{1}{2}\left\|\sum_s\widetilde{\Delta W}_s\right\|_F^2
+\frac{1}{2}\left\|\sum_s\widetilde U_s\boldsymbol{\sigma}_s\right\|_2^2
+\frac{1}{2}\left\|\sum_s\widetilde V_s\boldsymbol{\sigma}_s\right\|_2^2,
$}
\label{eq:global_consensus_objective}
\end{equation}
where $\widetilde{\Delta W}_s =
\widetilde U_s\operatorname{diag}(\boldsymbol{\sigma}_s)
\widetilde V_s^\top$ and the constant terms that do not affect optimization are omitted.
However, direct joint optimization is challenging due to task coupling. We therefore employ Minorization-Maximization (MM)~\cite{Hunter01022004} to construct and maximize a tight lower bound based on the previous iteration, yielding a task-specific surrogate objective:
\begin{equation}
\resizebox{0.90\columnwidth}{!}{$\displaystyle
\max_{\{P_s,Q_s\}_{s=1}^T}
\left\langle\sum_s\widetilde{\Delta W}_s,M\right\rangle_F
+\left\langle\sum_s\widetilde U_s\boldsymbol{\sigma}_s,m_u\right\rangle
+\left\langle\sum_s\widetilde V_s\boldsymbol{\sigma}_s,m_v\right\rangle,
$}
\label{eq:mm_consensus_surrogate}
\end{equation}
where \(M=\frac{1}{T}\sum_s
\widetilde{\Delta W}_s\),
\(m_u=\frac{1}{T}\sum_s
\widetilde U_s\boldsymbol{\sigma}_s\), and
\(m_v=\frac{1}{T}\sum_s
\widetilde V_s\boldsymbol{\sigma}_s\)
are the global consensus representations.
By the linearity of the inner product, the surrogate
decomposes into independent objectives. For task \(s\),
we maximize the following objective function \(J_s\):
\begin{equation}
\resizebox{0.8\columnwidth}{!}{$\displaystyle
J_s=\left\langle\widetilde{\Delta W}_s,M\right\rangle_F
+\left\langle\widetilde U_s\boldsymbol{\sigma}_s,m_u\right\rangle
+\left\langle\widetilde V_s\boldsymbol{\sigma}_s,m_v\right\rangle.
$}
\label{eq:task_consensus_objective}
\end{equation}
Aligning each task with the global consensus representations avoids explicitly evaluating alignment between $T^2$ task pairs, reducing the computation required for cross-task coordination. To further reduced the cost of consensus recomputation, we refresh the consensus every $N_I$ rotation steps using the current rotated task vectors and weighted singular directions, allowing subsequent updates to reflect changes across all tasks. We perform $N_T$ rotation steps in total to control the overall optimization budget.

To optimize \Cref{eq:task_consensus_objective} under the
orthogonality constraints, we first compute
the Euclidean gradients of \(J_s\) with respect to these
rotation matrices:
\begin{equation}
\resizebox{0.7\columnwidth}{!}{$\displaystyle
\begin{aligned}
G_{P_s}
&=\frac{\partial J_s}{\partial P_s}
=\left(M\widetilde V_s\Sigma_s
+m_u\boldsymbol{\sigma}_s^\top\right)U_s^\top,\\
G_{Q_s}
&=\frac{\partial J_s}{\partial Q_s}
=\left(M^\top\widetilde U_s\Sigma_s
+m_v\boldsymbol{\sigma}_s^\top\right)V_s^\top.
\end{aligned}
$}
\label{eq:rotation_gradients}
\end{equation}
Following the implementations in~\cite{hu2015jointly}, we construct the skew-symmetric matrices
\(\nabla{P_s}=G_{P_s}P_s^\top-P_sG_{P_s}^\top\) and
\(\nabla{Q_s}=G_{Q_s}Q_s^\top-Q_sG_{Q_s}^\top\).
We then apply the Cayley transform~\cite{wen2013feasible} to obtain the opimization of \(P_s\) and \(Q_s\):
\begin{equation}
\resizebox{0.7\columnwidth}{!}{$\displaystyle
\begin{aligned}
P_s
&\leftarrow \left(I-\frac{\tau}{2}\nabla_{P_s}\right)^{-1}
  \left(I+\frac{\tau}{2}\nabla_{P_s}\right) P_s,\\
Q_s
&\leftarrow\left(I-\frac{\tau}{2}\nabla_{Q_s}\right)^{-1}
  \left(I+\frac{\tau}{2}\nabla_{Q_s}\right) Q_s.
\end{aligned}
$}
\label{eq:cayley_rotation_update}
\end{equation}
$\tau$ is the step size for updating rotation matrix. The overall optimization procedure is presented in \cref{alg:r2m}. 

\begin{algorithm}[t]
\caption{\textbf{Rotate to Merge (R2M)}}
\label{alg:r2m}
\footnotesize
\begin{enumerate}[label=\arabic*:, leftmargin=*, widest=26,
                  nosep, topsep=2pt]
    \item \textbf{Input:} Base weight $W_0$, task vectors
          $\{\Delta W_s\}_{s=1}^{T}$,
          total steps $N_T$, refresh interval $N_I$, step size $\tau$,
          and weighting strength $\beta$
    \item \textbf{Output:} Merged weight $W_{\mathrm{merge}}$

        \item \textcolor{blue!70!black}{$\triangleright$\ 
          \textbf{Step 1:} Trim, decompose}
    \item \textbf{for} $s=1,\ldots,T$ \textbf{do}
    \item \quad TIES trimming: $\Delta W_s
          \gets \operatorname{TopK}_{\rho}(\Delta W_s)$
    \item \quad Rank-$r$ SVD: $\Delta W_s
          \approx U_s\Sigma_s(V_s)^\top$,$\boldsymbol{\sigma}_s=\operatorname{diag}(\Sigma_s)$
    \item \quad Initialize rotations: $P_s,Q_s\gets I$,$(\widetilde U_s,\widetilde V_s)\gets(P_sU_s,Q_sV_s)$
    \item \textbf{end for}

    \item \textcolor{blue!70!black}{$\triangleright$\ 
          \textbf{Step 2:} Optimize subspace rotations}
    \item \textbf{for} $k=1,\ldots,N_T$ \textbf{do}
    \item \quad \textbf{if} $(k-1)\bmod N_I=0$ \textbf{then}
    \item \qquad
          $M\gets\frac{1}{T}\sum_s\widetilde U_s\Sigma_s\widetilde V_s^\top$
    \item \qquad
          $m_u\gets\frac{1}{T}\sum_s\widetilde U_s\boldsymbol{\sigma}_s$,
          $m_v\gets\frac{1}{T}\sum_s\widetilde V_s\boldsymbol{\sigma}_s$
    \item \quad \textbf{end if}
    \item \quad \textbf{for} $s=1,\ldots,T$ \textbf{do}
    \item \qquad Measure cross-task interaction in subspace using~\cref{eq:task_consensus_objective}
    \item \qquad Compute $G_{P_s},G_{Q_s}$ using Eq.~\eqref{eq:rotation_gradients}
    \item \qquad Set $\nabla_R\gets G_R R^\top-RG_R^\top$
          for $R\in\{P_s,Q_s\}$
    \item \qquad Update $P_s,Q_s$ using Eq.~\eqref{eq:cayley_rotation_update}
    \item \qquad Refresh $\widetilde U_s,\widetilde V_s$ using Eq.~\eqref{eq:rotate_matrices}
    \item \quad \textbf{end for}
    \item \textbf{end for}

    \item \textcolor{blue!70!black}{$\triangleright$\ 
          \textbf{Step 3:} Merge with energy-aware weights}
    \item Compute task norms: $F_s \gets \lVert\Delta W_s\rVert_F$
          for all $s$
    \item Set merging weights $\{\lambda_s\}_{s=1}^{T}$ using
          Eqs.~\eqref{eq:normalized_energy_weight}
          and~\eqref{eq:energy_aware_merging_weight}
    \item \textbf{return}
          $W_0+\sum_{s=1}^{T}
          \lambda_s\widetilde U_s\Sigma_s\widetilde V_s^\top$
\end{enumerate}
\end{algorithm}
\subsection{Energy-Aware Model Merging}
\label{sec:merged_model}

With the optimized task-specific rotation matrices, we proceed to merge the resulting rotated task vectors into a unified model. Inspired by the reweighting strategies in prior work~\cite{pmlr-v267-wei25k}, we assign each task an energy-aware merging coefficient to balance contributions across tasks and mitigate the dominance of updates with disproportionately large energies during model merging. Specifically, we measure the energy of each task vector using its Frobenius norm $F_s=||\Delta W_s||_F$. We then assign each task an inverse-norm weight with exponent $p=\frac{1}{2}$, normalized to have a unit mean:
\begin{equation}
\widehat q_s
=
\frac{T F_s^{-1/2}}
{\sum_{t=1}^{T}F_t^{-1/2}}.
\label{eq:normalized_energy_weight}
\end{equation}

To balance energy-aware reweighting with uniform merging, we interpolate the normalized weights with uniform coefficients:
\begin{equation}
\lambda_s
=
(1-\beta)+\beta\widehat q_s,
\qquad \beta\in[0,1].
\label{eq:energy_aware_merging_weight}
\end{equation}
where $\beta\in[0,1]$ controls the reweighting strength,
ranging from uniform weighting ($\beta=0$) to fully
energy-aware weighting ($\beta=1$).The resulting coefficients satisfy $\sum_{s=1}^{T}\lambda_s=T$.

Finally, we construct the merged model by aggregating
the rotated task vectors with their corresponding
merging coefficients:
{
\setlength{\abovedisplayskip}{4pt}
\setlength{\belowdisplayskip}{4pt}
\setlength{\abovedisplayshortskip}{2pt}
\setlength{\belowdisplayshortskip}{2pt}
\begin{equation}
W_{\mathrm{merge}}
=
W_0+
\sum_{s=1}^{T}
\lambda_s
\widetilde U_s
\Sigma_s
\widetilde V_s^\top.
\label{eq:merged_model_construction}
\end{equation}
}
This energy-aware aggregation mitigates the dominance
of high-magnitude task vectors while leveraging the
subspace rotations learned by R2M.

% experiment
\begin{table*}[t]
\centering
\caption{
Task-wise absolute accuracy(\%) results on MM-Merge-Bench in eight seen tasks and
four unseen tasks. Among merging methods, the best result in each
column is bold and the second-best is underlined. 
}
\vspace{-0.3cm}
\label{tab:vlm_results}
\setlength{\tabcolsep}{2pt}
\renewcommand{\arraystretch}{1.1}
\resizebox{0.88\textwidth}{!}{
\begin{tabular}{l*{8}{c}>{\columncolor{LightRed}}c|*{4}{c}>{\columncolor{LightRed}}c}
\toprule
& \multicolumn{9}{c|}{Seen Tasks}
& \multicolumn{5}{c}{Unseen Tasks} \\
\cmidrule(lr){2-10}
\cmidrule(lr){11-15}
Method
& SciQA & Image & VQA & REC & OCR & VizWiz & Flickr & IconQA & Avg.
& AVQA & Image-R & S2W & TabMWP & Avg. \\
\midrule

Individual
& 83.74 & 96.02 & 67.58 & 43.40 & 65.50 & 64.80 & 57.29 & 75.54 & 69.23
& -- & -- & -- & -- & -- \\

Zero-Shot
& 63.72 & 40.87 & 62.88 & 36.10 & 41.16 & 41.03 & 49.07 & 14.09 & 43.37
& 51.62 & 28.27 & 5.98 & 15.01 & 25.22 \\

Multi-Task
& 76.90 & 74.08 & 67.05 & 35.98 & 65.37 & 66.67 & 56.09 & 66.87 & 63.62
& 76.33 & 41.39 & 8.34 & 18.20 & 36.06 \\

\midrule

Task Arithmetic
& 71.94 & 57.49 & 67.06 & 38.90 & 62.87 & 44.80 & 49.20 & 39.21 & 53.93
& 74.78 & 37.37 & 7.52 & 13.57 & 33.31 \\

DARE
& 71.59 & 57.25 & 66.26 & 39.38 & 62.56 & 43.99 & 49.13 & 39.59 & 53.84
& 73.75 & 37.67 & 7.56 & 13.62 & 33.15 \\

TIES-Merging
& 71.49 & 55.88 & 66.73 & 39.67 & \textbf{65.12} & 44.35 & 47.06 & 34.46 & 53.09
& 74.31 & 38.44 & 7.47 & 13.23 & 33.14 \\

PCB-Merging
& 71.10 & 57.82 & \textbf{67.59} & 38.22 & \underline{64.35} & 44.58 & 48.90 & 37.01 & 53.70
& 74.57 & 36.28 & 7.84 & 15.44 & 33.53 \\
TSV-M & 75.66 & \textbf{78.61} & 59.48 & 41.92 & 41.71 & 41.19 & 52.23 & 45.97 & 54.60
& 77.29 & 42.72 & \textbf{11.12} & 13.80 & 36.23 \\
DC-Merge
& \underline{77.05} & \underline{73.33} & 65.87 & \underline{47.88} & 59.66 & 45.23 & \textbf{55.06} & \textbf{52.92} & \underline{59.63}
& \underline{79.30} & \underline{50.24} & \underline{10.88} & \textbf{18.94} & \underline{39.84} \\

RobustMerge
& 73.43 & 65.54 & \underline{67.20} & 44.80 & 62.97 & \textbf{46.61} & 52.80 & 45.90 & 57.33
& \underline{79.30} & 45.79 & 9.23 & 17.62 & 37.99 \\
\midrule

{\bf Ours}
& \textbf{82.55} & 72.28 & 66.48 & \textbf{48.01} & 61.31 & \underline{46.24} & \underline{54.48} & \underline{50.96} & \cellcolor{LightRed} \textbf{60.29}
& \textbf{80.44} & \textbf{51.53} & 10.11 & \underline{18.77} & \cellcolor{LightRed}  \textbf{40.21} \\
\bottomrule
\end{tabular}
}
\end{table*}

\section{Experiments}
\label{sec:experiments}

We evaluate R2M on varied model merging benchmarks covering multimodal generative tasks and vision tasks. We compare R2M with existing merging methods in LoRA setting to assess the effectiveness of each key component.% Please refer to the supplementary for more details.

\subsection{Datasets}
\paragraph{MultiModal Model Merging.}
Following~\cite{zeng2026robustmerge}, we use MultiModal Merging Benchmark (MM-MergeBench)~\cite{zeng2026robustmerge} for multimodal generative tasks model merging. The benchmark consists of eight multimodal tasks including ScienceQA~\cite{scienqa}, ImageNet~\cite{imangenet}, VQAv2~\cite{VQAv2}, REC-COCO~\cite{REC-COCO,REC-COCO2}, OCRVQA~\cite{OCRVQA}, Flickr30k ~\cite{flickr30k1,flickr30k2}, VizWiz-caption~\cite{Vizwiz}, IconQA~\cite{Iconqa}. These tasks include diverse multimodal capabilities such as question answering, captioning and classification.
% , enabling an evaluation of model merging across different generative tasks. 
To assess generalization to unseen tasks, we further include four additional datasets: ImageNet-R~\cite{ImageNet-R}, AOKVQA~\cite{A-OKVQA}, Screen2Word~\cite{Screen2Words}, and TabMWP~\cite{TabMWP}. ImageNet-R evaluates image classification robustness under distribution shifts, while A-OKVQA assesses visual question answering. Screen2Words focuses on mobile user interface understanding and description generation, whereas TabMWP evaluates tabular understanding and mathematical reasoning.

\paragraph{Vision Model Merging.} For vision tasks, following prior work~\cite{task_arithmetic,dcmerge},
we use the 8-, 12-, and 16-task CLIP model merging benchmarks. The eight-task benchmark comprises Cars~\cite{Stanford_Cars}, DTD~\cite{DTD}, EuroSAT~\cite{EuroSAT}, GTSRB~\cite{GTSRB}, MNIST~\cite{MNIST}, RESISC45~\cite{RESISC45}, SUN397~\cite{SUN397}, and SVHN~\cite{SVHN}. The twelve-task benchmark extends this set with CIFAR100~\cite{CIFAR100}, Flowers102~\cite{Flowers102}, Oxford-IIIT Pet~\cite{Oxford_pet}, and STL10~\cite{STL10}. The sixteen-task benchmark further incorporates FER2013~\cite{FER2013}, CIFAR10~\cite{CIFAR100}, FashionMNIST~\cite{FashionMNIST}, and RenderedSST2~\cite{RenderedSST2}. These datasets include diverse recognition tasks, allowing us to evaluate the performance of merged model.

\subsection{Implementation Details}
We conduct all experiments in the LoRA setting, strictly following
RobustMerge~\cite{zeng2026robustmerge} for multimodal generation tasks and DC-Merge~\cite{dcmerge} for vision tasks, with all methods using exactly the same task-specific checkpoints, data splits, and evaluation procedures within each benchmark. We implement \method~using the implementation of RobustMerge.
We apply the magnitude-based trimming step of TIES-Merging~\cite{ties_merging} for task vectors with $\rho=0.7$. Motivated by singular value smoothing in DC-Merge~\cite{dcmerge},
we redistribute the selected singular values using an exponential decay profile to regularize abrupt local variations in spectral decay. The resulting profile has a constant ratio between consecutive singular values within the selected range, while preserving their sum. 
We perform $N_T=16$ rotation updates with a step size of $\tau=0.04$, refreshing the consensus representations every $N_I=10$ steps. For energy-aware aggregation, we set the weighting strength to $\beta=0.55$. More implementation details are provided in the supplementary.

\label{sec:vision_results}
\begin{table*}[t]
\centering
\caption{Average performance(\%) of vision model merging across different
model architectures and task counts. Among merging methods,
the best results are bold and the second-best are underlined.}
\vspace{-0.2cm}
\label{tab:vision_results}
\setlength{\tabcolsep}{5pt}
\renewcommand{\arraystretch}{1.1}
\resizebox{0.78\textwidth}{!}{
\begin{tabular}{lccc|ccc|ccc}
\toprule
& \multicolumn{3}{c|}{ViT-B-32}
& \multicolumn{3}{c|}{ViT-B-16}
& \multicolumn{3}{c}{ViT-L-14} \\
\cmidrule(lr){2-4}
\cmidrule(lr){5-7}
\cmidrule(lr){8-10}
Method
& 8 tasks & 12 tasks & 16 tasks
& 8 tasks & 12 tasks & 16 tasks
& 8 tasks & 12 tasks & 16 tasks \\
\midrule

Individual
& 87.82 & 88.90 & 87.50
& 89.71 & 90.76 & 89.11
& 92.36 & 93.57 & 92.11 \\

\midrule

Task Arithmetic
& 52.80 & 60.76 & 60.04
& 57.70 & 64.26 & 62.40
& 68.29 & 73.69 & 69.98 \\

KnOTS-TIES
& 55.93 & 63.03 & 61.78
& 60.80 & 66.35 & 64.31
& 73.61 & 75.64 & 72.19 \\

WUDI-Merging
& 55.25 & 62.20 & 61.24
& 58.95 & 65.29 & 64.59
& 69.78 & 74.25 & 71.79 \\

TSV-M
& 58.91 & 65.30 & 63.51
& 62.97 & 68.92 & 67.21
& 76.52 & 79.67 & 74.37 \\

Iso-CTS
& 63.01 & 66.28 & 64.61
& 69.06 & 71.52 & 69.88
& 81.64 & 81.35 & 77.50 \\

DC-Merge
& \underline{64.17} & \underline{68.40} & \underline{66.27}
& \underline{70.53} & \underline{73.12} & \underline{70.57}
& \underline{82.61} & \underline{83.62} & \textbf{79.53} \\

\midrule

Ours
& \textbf{65.09} & \textbf{68.64} & \textbf{66.47}
& \textbf{71.14} & \textbf{73.61} & \textbf{70.94}
& \textbf{82.91} & \textbf{83.79} & \underline{79.36} \\

\bottomrule
\end{tabular}
}
\end{table*}

\subsection{Results}
\label{sec:results}

\paragraph{Results on multimodal generative tasks.}

We first evaluate our method on multimodal merging tasks on MM-Merge-Bench~\cite{zeng2026robustmerge}. Following~\cite{zeng2026robustmerge}, we use LLaVA~\cite{llava}, which use ViT-L-336~\cite{radford2021learning} as vision encoder.
We strictly follow the training and evaluation protocol in RobustMerge~\cite{zeng2026robustmerge}, and compare our R2M with existing state-of-the-art methods for model merging, including Task Arithmetic~\cite{task_arithmetic}, DARE~\cite{dare}, TIES-Merging~\cite{ties_merging}, PCB-Merging~\cite{pcb_merging}, RobustMerge~\cite{zeng2026robustmerge}, TSV-M~\cite{tsvm} and DC-Merge~\cite{dcmerge}. We report all results in~\cref{tab:vlm_results}.

As shown in \cref{tab:vlm_results}, \method~achieves state-of-the-art average performance on seen tasks, reaching 60.29\% and outperforming two most recent methods, RobustMerge~\cite{zeng2026robustmerge} and DC-Merge~\cite{dcmerge} by 2.96\% and 0.66\%, respectively. Different merging methods excel on different tasks, while \method~remains close to the best-performing method across several capabilities. For example, its scores on VizWiz, and Flickr are only 0.37\%, and 0.58\% below the respective best results. Meanwhile, \method~improves ScienceQA by 5.50\% over DC-Merge, approaching the individual expert's performance (82.55\% versus 83.74\%) and improves REC by 3.21\% and 0.13\% over DC-Merge and RobustMerge, respectively. This combination of substantial gains and competitive performance across other tasks yields stronger overall integration of task-specific capabilities.

On unseen tasks, \method~achieves an average score of 40.21\%, exceeding RobustMerge and DC-Merge by 2.22\% and 0.37\%, respectively. It obtains the best results on AVQA and Image-R, while remaining close to the strongest baseline on S2W and TabMWP. Its average performance on unseen tasks also surpasses the Multi-Task baseline by 4.15\%. These results demonstrate that the benefits extend across multiple unseen tasks, supporting effective transfer beyond the tasks used for fine-tuning.

\paragraph{Results on vision tasks.}
Following DC-Merge~\cite{dcmerge}, we evaluate vision model merging with 8, 12, and 16 tasks using ViT-B/32, ViT-B/16, and ViT-L/14~\cite{radford2021learning,VIT}. We follow the setup in DC-Merge and use its released LoRA weights. We compare \method~with Task Arithmetice~\cite{task_arithmetic}, KnOTS-TIES~\cite{KnOTS-TIES}, WUDI-Merging~\cite{WUDI-Merging}, TSV-M~\cite{tsvm}, Iso-CTS~\cite{isocts}, and DC-Merge~\cite{dcmerge}. As shown in~\cref{tab:vision_results}, \method~achieves the best performance in eight of the nine configurations. Compared with the most recent state-of-the-art method, \ie, DC-Merge, \method~consistently improves performance across all six ViT-B/32 and ViT-B/16 configurations, with gains of up to 0.92\%. On ViT-L/14, it achieves the best results with 8 and 12 tasks and remains within 0.17\% of DC-Merge with 16 tasks. Additionally, compared to the second best method, \method~improves performance in all nine configurations by 1.06\%--2.43\%. These results show that the benefits extend across different backbones and task collections.

\begin{table}[t]
\centering
\caption{\textbf{Ablation study on MM-Merge-Bench.} ``Baseline'' merges task vectors without cross-task alignment. ``Baseline + G.'' adds global alignment between complete task vectors. ``Ours w/o EAW'' removes energy-aware weighting (EAW) from R2M, while ``Ours'' denotes the full method. Values in parentheses indicate absolute gains over ``Baseline''.}
\vspace{-0.2cm}
\label{tab:component_ablation}
\small
\setlength{\tabcolsep}{5pt}
\renewcommand{\arraystretch}{1.0}
\begin{tabular}{l|cc}
\toprule
Method & Seen Tasks & Unseen Tasks \\
\midrule
Baseline & 58.04 & 38.64 \\
Baseline + G. & 58.13 & 38.66 \\
\midrule
Ours w/o EAW
& 60.01 {\scriptsize(\textcolor{red}{+1.97})}
& 40.07 {\scriptsize(\textcolor{red}{+1.43})} \\
\textbf{Ours}
& \textbf{60.29} {\scriptsize(\textcolor{red}{+2.25})}
& \textbf{40.21} {\scriptsize(\textcolor{red}{+1.57})} \\
\bottomrule
\end{tabular}
\end{table}

\begin{figure*}[t!]
    \centering
    \includegraphics[width=0.95\textwidth]{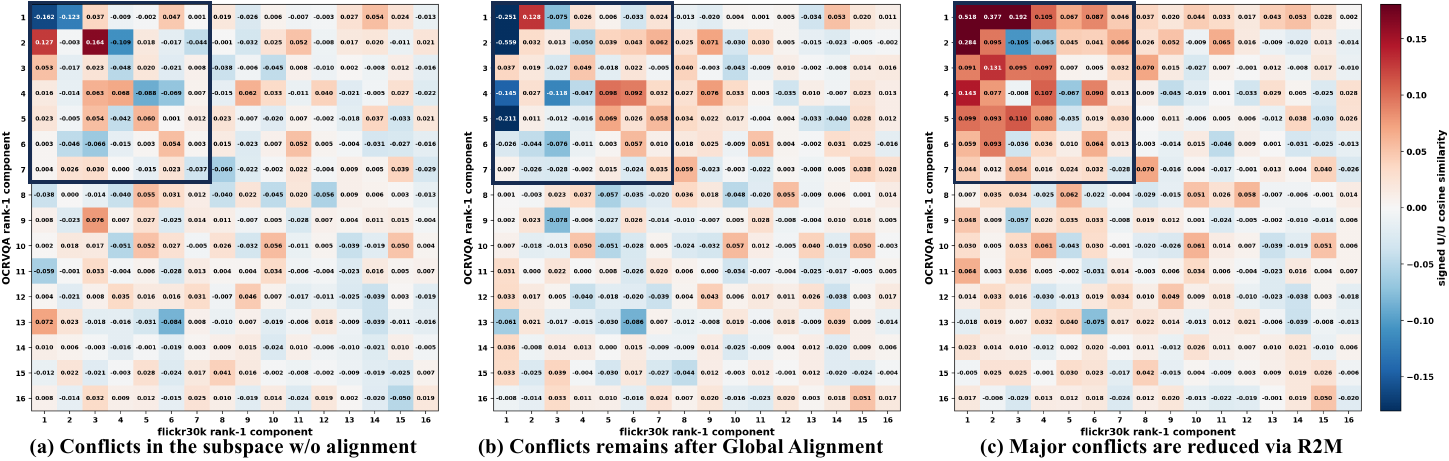}
    % \fbox{\rule{0pt}{5cm}\rule{0.95\textwidth}{0pt}}
    \vspace{-0.3cm}
    \caption{\textbf{Comparison of global alignment and \method.} 
    We analyze LoRA task vectors from LLaVA on MM-Merge-Bench~\cite{zeng2026robustmerge}, using the attention value projection (\texttt{v\_proj}) in layer~0. 
    The heatmaps show pairwise interactions between the output singular directions of OCRVQA and Flickr30k: (a) before alignment, (b) after global alignment of the complete task vectors, and (c) after applying \method. Negative similarities persist after global alignment, whereas \method~reduces directional opposition, particularly among the leading components highlighted by the black boxes. Red and blue indicate positive and negative similarities, respectively.
    }
    \label{fig:R2Mvisual}
\end{figure*}
\vspace{-0.1cm}
\subsection{Ablation results}
\vspace{-0.1cm}
\paragraph{Subspace rotation and energy-aware weighting.}
\begin{figure*}[t]
    \centering
    \makebox[\textwidth][c]{%
        \includegraphics[height=0.15\textwidth,keepaspectratio]
        {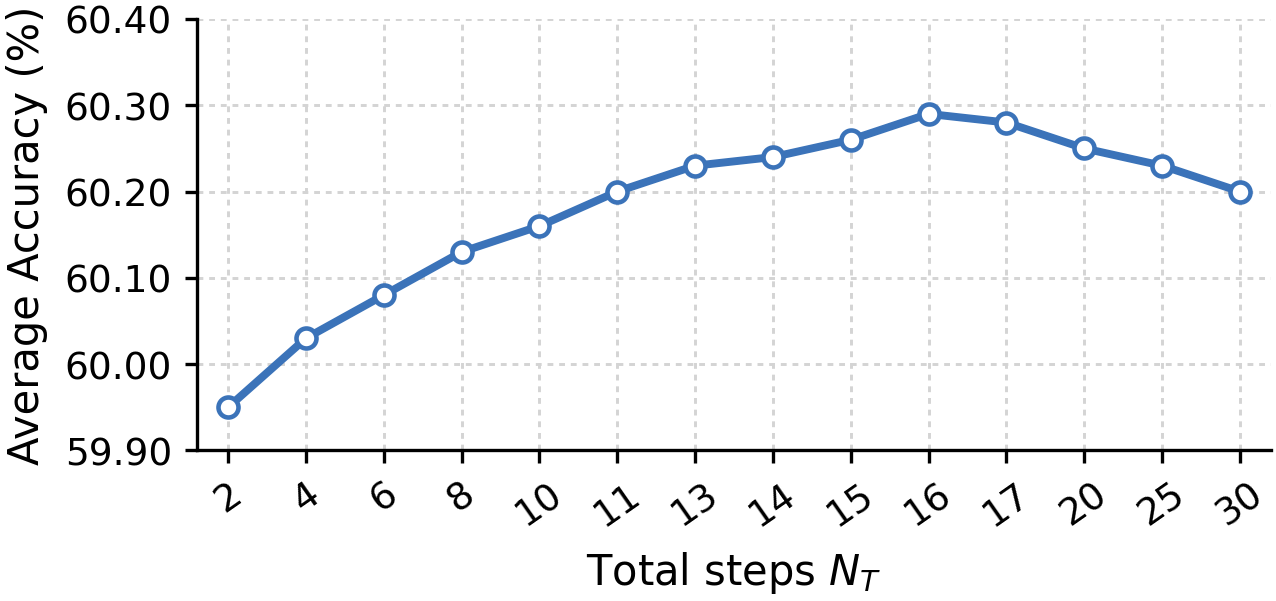}%
        \hspace{0.01\textwidth}%
        \includegraphics[height=0.15\textwidth,keepaspectratio]
        {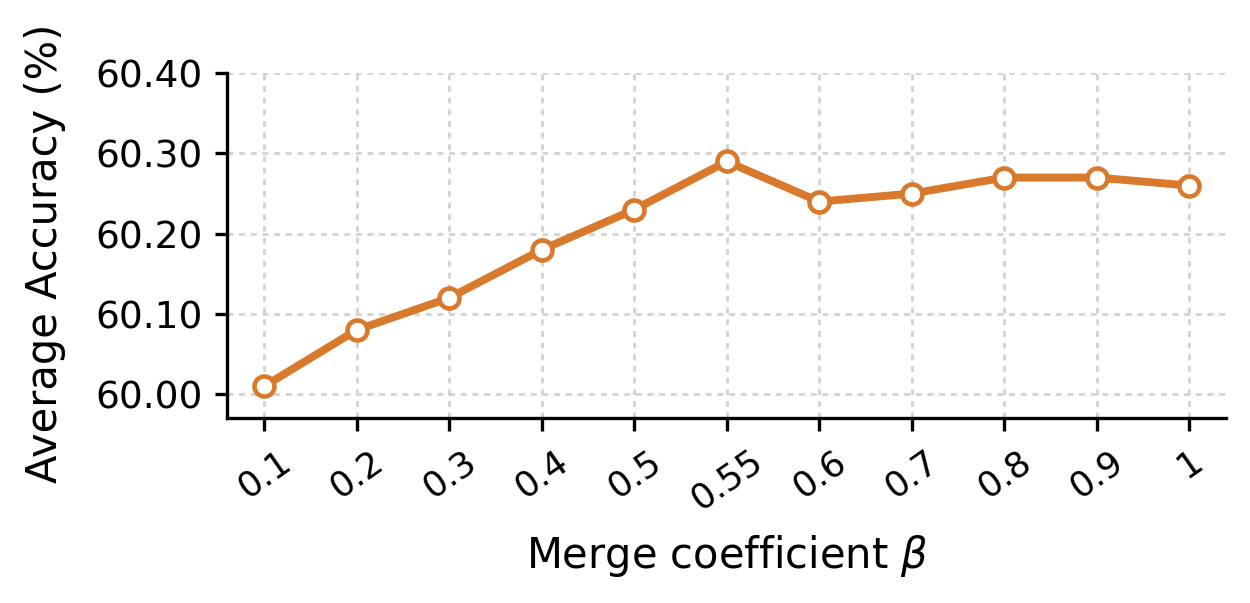}%
        \hspace{0.01\textwidth}%
        \includegraphics[height=0.15\textwidth,keepaspectratio]
        {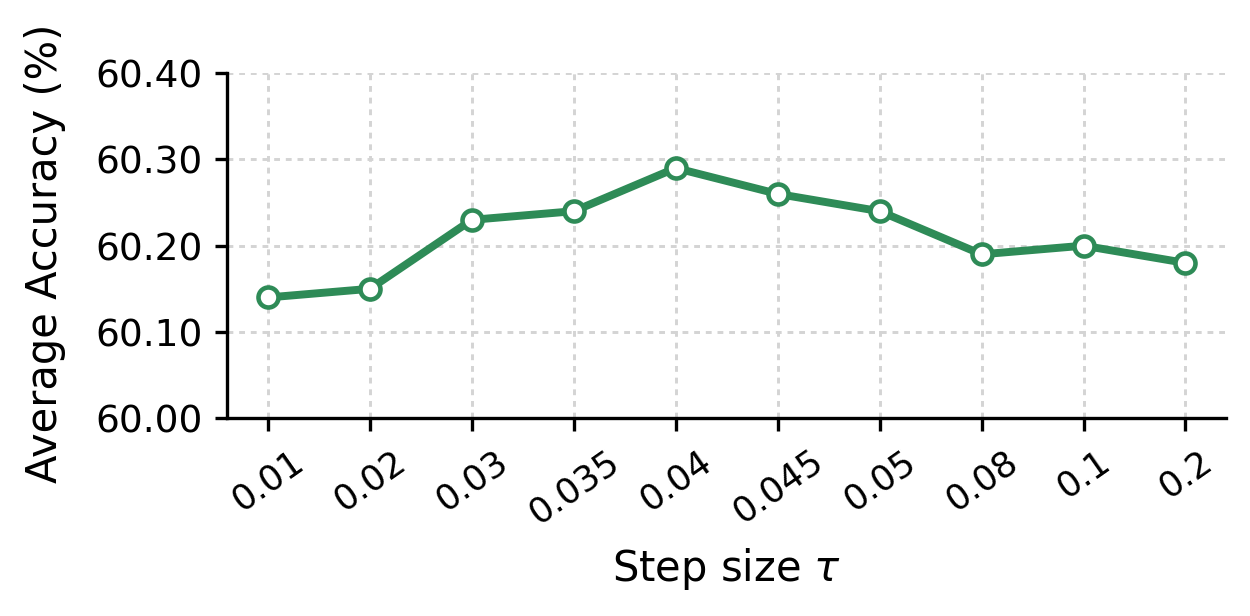}%
    }
    \vspace{-0.8cm}
    \caption{\textbf{Ablation studies of hyperparameter.} Average performance on MM-Merge Bench~\cite{zeng2026robustmerge} as a function of  the total number of total steps $N_T$ (left), the merge coefficient $\beta$ (middle), and the step size $\tau$ (right).}
    \label{fig:hyperparameter_ablation}
\end{figure*}

\cref{tab:component_ablation} compares global alignment, subspace rotation, and energy-aware weighting (EAW). Global alignment improves the baseline by only 0.09\% on seen tasks and 0.02\% on unseen tasks. In contrast, subspace rotation without EAW yields gains of 1.97\% and 1.43\%, respectively. \cref{fig:R2Mvisual} illustrates the corresponding difference in directional alignment: negative similarities among the leading input singular directions persist after global alignment, whereas \method~shifts these relationships toward positive agreement. Together, these results support explicitly coordinating singular directions to address local opposition that global alignment over task vectors can leave unresolved.

EAW further improves performance by 0.28\% and 0.14\% on seen and unseen tasks, respectively. Orthogonal rotations preserve update norms, so differences in task-update magnitude remain after directional coordination. EAW addresses this by adjusting the relative task contributions during aggregation. The full method achieves total gains of 2.25\% and 1.57\% over the baseline on seen and unseen tasks, respectively, showing that directional coordination provides the main improvement while magnitude balancing offers an additional benefit.

\paragraph{Merging different numbers of tasks via \method.}
\begin{table}[t]
\centering
\caption{\textbf{Merging different numbers of tasks on MM-Merge-Bench.} We report average accuracy (\%) for \method~and the baseline using the same task subset in each setting. Values in parentheses indicate gains over the baseline in percentage points.}
\vspace{-0.3cm}
\label{tab:rotation_task_count}
\footnotesize
\setlength{\tabcolsep}{3pt}
\renewcommand{\arraystretch}{1.3}
\begin{tabular}{@{}lcccc@{}}
\toprule
Method & 2 tasks & 4 tasks & 6 tasks & 8 tasks \\
\midrule
Baseline
& 81.79 & 63.11 & 60.54 & 58.04 \\
Ours
& 84.49 {\scriptsize(\textcolor{red}{+2.70})}
& 65.85 {\scriptsize(\textcolor{red}{+2.74})}
& 62.83 {\scriptsize(\textcolor{red}{+2.29})}
& 60.24 {\scriptsize(\textcolor{red}{+2.20})} \\
\bottomrule
\end{tabular}
\end{table}
We compare \method~with the baseline on 2, 4, 6, and 8 tasks which are subset of MM-Merge-Bench~\cite{zeng2026robustmerge} to further evaluate \method~by varying different task size. As shown in \cref{tab:rotation_task_count}, \method~improves average accuracy across all four settings, with gains over 2.20\%. These results show that the benefit extends beyond merging a single task pair and persists when integrating a larger collection of task-specific updates.

\paragraph{Hyperparameter analysis.}
We examine the total rotation steps $N_T$, weighting strength
$\beta$, and step size $\tau$ in~\cref{fig:hyperparameter_ablation}. 
In~\cref{fig:hyperparameter_ablation} (left), performance improves as $N_T$ increases. The performance reaches the peak at $N_T=16$ and remains similar results for with more rotation steps. This shows that \method's best observed performance with a small rotation budget.
For $\beta$ in~\cref{fig:hyperparameter_ablation} (middle), performance improves up to 0.55 and remains near its peak at larger values. The best tested step size is $\tau=0.04$ in~\cref{fig:hyperparameter_ablation} (right). 
Average accuracy varies by less than 0.3\% in both sweep, indicating that \method~is relatively insensitive to these hyperparameters within the tested ranges.

\section{Conclusion and Future Work}

In this paper, we demonstrate that favorable global alignment between complete task vectors can conceal conflicts among their singular components. We introduce Rotate to Merge (\method), which jointly learns orthogonal rotations of input and output singular directions under a singular value weighted alignment objective. A global consensus formulation coordinates these rotations across tasks, while energy-aware weighting balances their contributions during aggregation. Extensive experiments on vision and vision-language benchmarks demonstrate the effectiveness of \method~across different backbones and numbers of merged tasks, with benefits extending to unseen tasks. 

Despite its effectiveness, our evaluation focuses on LoRA adaptations from shared pretrained initializations, and directional alignment does not explicitly capture the effects of updates on model predictions. Future work will explore extensions to fully finetuned models and coordination criteria that account for functional compatibility.

\section*{Acknowledgement}
We thank Omar Emara and Nan Lu for their valuable feedback and comments.

\section*{LLM Usage Statement}
We use Codex (OpenAI) to assist with manuscript writing, including correcting grammars and rephrasing drafts written by authors to improve clarify. 
We also used it for LaTeX typesetting suggestions, drafting commands for running experiments, and generating plotting code that the authors subsequently adapted to visualize the experimental results.
The research idea, method design, experiments and analysis are the authors’ own. All LLM-assisted content was reviewed and verified by the authors, who take full responsibility for the paper.

\clearpage
\maketitlesupplementary
% \appendix

\appendix
\section{Theoretical Derivations}
\subsection{Derivation of the Global Consensus Objective}
We derive the global consensus objective in Eq.~\eqref{eq:global_consensus_objective} from the pairwise alignment objective in Eq.~\eqref{eq:joint_alignment_objective}. Recall the pairwise alignment objective:
\begin{equation}
\resizebox{0.88\columnwidth}{!}{$
\displaystyle
\begin{gathered}
\max_{\{P_s,Q_s\}}
\sum_{s<t}
\boldsymbol{\sigma}_t^\top
\Big[
(\widetilde U_t^\top\widetilde U_s+\mathbf{1})
\odot
(\widetilde V_t^\top\widetilde V_s+\mathbf{1})
\Big]
\boldsymbol{\sigma}_s,
\\[-2pt]
\text{s.t.}\quad
P_s^\top P_s=I,\quad
Q_s^\top Q_s=I,\quad
\forall s,t\in[1,2,\ldots,T].
\end{gathered}
$}
\label{eq:joint_alignment_objective_recall}
\end{equation}
Expanding the Hadamard product, we obtain:
\begin{equation}
\resizebox{0.90\columnwidth}{!}{$
\displaystyle
\begin{aligned}
&\sum_{s<t}\boldsymbol{\sigma}_t^\top
\Big[(\widetilde U_t^\top\widetilde U_s+\mathbf{1})
\odot(\widetilde V_t^\top\widetilde V_s+\mathbf{1})\Big]
\boldsymbol{\sigma}_s\\
={}&\sum_{s<t}\boldsymbol{\sigma}_t^\top
\Big[(\widetilde U_t^\top\widetilde U_s)
\odot(\widetilde V_t^\top\widetilde V_s)\Big]
\boldsymbol{\sigma}_s
+\sum_{s<t}\boldsymbol{\sigma}_t^\top
\widetilde U_t^\top\widetilde U_s
\boldsymbol{\sigma}_s\\
&+\sum_{s<t}\boldsymbol{\sigma}_t^\top
\widetilde V_t^\top\widetilde V_s
\boldsymbol{\sigma}_s
+\sum_{s<t}
(\mathbf{1}^\top\boldsymbol{\sigma}_t)
(\mathbf{1}^\top\boldsymbol{\sigma}_s).
\end{aligned}
$}
\label{eq:app_hadamard_expansion}
\end{equation}
Since the singular values remain fixed during optimization, the last term is constant and can be omitted without affecting the optimal solutions. For the first of the remaining three terms in Eq.~\eqref{eq:app_hadamard_expansion}, we apply the identity $\langle ab^\top,cd^\top\rangle_F=(a^\top c)(b^\top d)$ to rewrite it as follows:
\begin{equation}
\resizebox{0.65\columnwidth}{!}{$
\displaystyle
\begin{aligned}
\sum_{s<t}&\boldsymbol{\sigma}_t^\top
\Big[
(\widetilde U_t^\top\widetilde U_s)
\odot
(\widetilde V_t^\top\widetilde V_s)
\Big]
\boldsymbol{\sigma}_s\\
&=
\sum_{s<t} \sum_{i,j}
\sigma_{t,i}\sigma_{s,j}
(\widetilde u_{t,i}^\top\widetilde u_{s,j})
(\widetilde v_{t,i}^\top\widetilde v_{s,j})\\
&=
\sum_{s<t} \left\langle
\widetilde{\Delta W}_t,
\widetilde{\Delta W}_s
\right\rangle_F.
\end{aligned}
$}
\label{eq:app_frobenius}
\end{equation}
where $\widetilde{\Delta W}_a =
\widetilde U_a\operatorname{diag}(\boldsymbol{\sigma}_a)
\widetilde V_a^\top,\quad a\in\{s,t\}$,
denotes the rotated task-specific update. The remaining two terms can be rewritten by the associativity of matrix multiplication as:
\begin{equation}
\resizebox{0.65\columnwidth}{!}{$
\displaystyle
\begin{aligned}
\sum_{s<t}\boldsymbol{\sigma}_t^\top
\widetilde U_t^\top\widetilde U_s
\boldsymbol{\sigma}_s
&=
\sum_{s<t}(\widetilde U_t\boldsymbol{\sigma}_t)^\top
(\widetilde U_s\boldsymbol{\sigma}_s),\\
\sum_{s<t}\boldsymbol{\sigma}_t^\top
\widetilde V_t^\top\widetilde V_s
\boldsymbol{\sigma}_s
&=
\sum_{s<t}(\widetilde V_t\boldsymbol{\sigma}_t)^\top
(\widetilde V_s\boldsymbol{\sigma}_s).
\end{aligned}
$}
\label{eq:app_directional}
\end{equation}

For any set of matrices $\{X_s\}_{s=1}^{T}$, the pairwise inner products satisfy $\sum_{s<t}\langle X_s,X_t\rangle_F = \frac12\|\sum_s X_s\|_F^2 - \frac12\sum_s\|X_s\|_F^2$, which also holds for vectors under the Euclidean inner product. The orthogonality of $P_s$ and $Q_s$ preserves the orthonormality of the rotated singular vectors, ensuring $\|\widetilde{\Delta W}_s\|_F^2 = \|\widetilde U_s\boldsymbol{\sigma}_s\|_2^2 = \|\widetilde V_s\boldsymbol{\sigma}_s\|_2^2 = \|\boldsymbol{\sigma}_s\|_2^2$. These squared-norm terms are constant during optimization and can therefore be omitted without affecting the optimal solutions. After omitting the terms independent of the rotation
matrices and applying the pairwise inner product identity to Eqs.~\eqref{eq:app_frobenius} and ~\eqref{eq:app_directional}, maximizing Eq.~\eqref{eq:joint_alignment_objective_recall} is equivalent to maximizing:
\begin{equation}
\resizebox{0.85\columnwidth}{!}{$
\displaystyle
\begin{aligned}\quad
&\frac12\left\|\sum_s\widetilde{\Delta W}_s\right\|_F^2
+\frac12\left\|\sum_s\widetilde U_s\boldsymbol{\sigma}_s\right\|_2^2
+\frac12\left\|\sum_s\widetilde V_s\boldsymbol{\sigma}_s\right\|_2^2.
\end{aligned}
$}
\label{eq:app_global_consensus}
\end{equation}
This establishes the equivalence between the pairwise alignment objective in Eq.~\eqref{eq:joint_alignment_objective} and the global consensus objective in ~\eqref{eq:global_consensus_objective}.

\subsection{Derivation of the Minorization-Maximization Surrogate Objective}
We derive the Minorization-Maximization (MM)~\cite{Hunter01022004} surrogate objective in Eq.~\eqref{eq:mm_consensus_surrogate} from the global consensus objective in ~\eqref{eq:global_consensus_objective}. Recall the global consensus objective:
\begin{equation}
\resizebox{0.88\columnwidth}{!}{$
\displaystyle
\begin{aligned}
\max_{\{P_s,Q_s\}}\quad
&\frac12\left\|\sum_s\widetilde{\Delta W}_s\right\|_F^2
+\frac12\left\|\sum_s\widetilde U_s\boldsymbol{\sigma}_s\right\|_2^2
+\frac12\left\|\sum_s\widetilde V_s\boldsymbol{\sigma}_s\right\|_2^2,\\
\text{s.t.}\quad
&P_s^\top P_s=I,\quad Q_s^\top Q_s=I,\quad \forall s\in\{1,\ldots,T\}.
\end{aligned}
$}
\label{eq:app_mm_original}
\end{equation}
For any matrices $X$ and $Y$ of the same dimensions, the non-negativity of $\|X-Y\|_F^2$ implies:
\begin{equation}
\frac12\|X\|_F^2 \geq \langle X,Y\rangle_F-\frac12\|Y\|_F^2,
\label{eq:app_mm_inequality}
\end{equation}
where equality holds if and only if $X=Y$, which holds for vectors under the Euclidean norm. The global consensus quantities are defined as $M=\frac1T\sum_s\widetilde{\Delta W}_s$, $\mathbf m_u=\frac1T\sum_s\widetilde U_s\boldsymbol{\sigma}_s$, and $\mathbf m_v=\frac1T\sum_s\widetilde V_s\boldsymbol{\sigma}_s$, evaluated using the previous iteration. Applying Eq.~\eqref{eq:app_mm_inequality} to the three squared-norm terms in Eq.~\eqref{eq:global_consensus_objective} , we have
\begin{equation}
\resizebox{0.75\columnwidth}{!}{$
\displaystyle
\begin{aligned}
\frac12\left\|\sum_s\widetilde{\Delta W}_s\right\|_F^2
&\geq T\left\langle\sum_s\widetilde{\Delta W}_s,M\right\rangle_F-\frac{T^2}{2}\|M\|_F^2,\\[5pt]
\frac12\left\|\sum_s\widetilde U_s\boldsymbol{\sigma}_s\right\|_2^2
&\geq T\left\langle\sum_s\widetilde U_s\boldsymbol{\sigma}_s,\mathbf m_u\right\rangle-\frac{T^2}{2}\|\mathbf m_u\|_2^2,\\[5pt]
\frac12\left\|\sum_s\widetilde V_s\boldsymbol{\sigma}_s\right\|_2^2
&\geq T\left\langle\sum_s\widetilde V_s\boldsymbol{\sigma}_s,\mathbf m_v\right\rangle-\frac{T^2}{2}\|\mathbf m_v\|_2^2.
\end{aligned}
$}
\label{eq:app_mm_lower_bounds}
\end{equation}

\begin{table*}[t!]
\centering
\caption{Task-wise absolute accuracy (\%) result on ViT-B/32 with eight tasks. The best and second-best merging results in each column are shown in bold and underlined, respectively.}
\label{tab:vitb32_8task_per_dataset}
\small
\setlength{\tabcolsep}{5pt}
\begin{tabular}{lccccccccc}
\toprule
\multirow{2}{*}{Method} & \multicolumn{9}{c}{Datasets} \\
\cmidrule(lr){2-10}
& Cars & DTD & EuroSAT & GTSRB & MNIST
& RESISC45 & SUN397 & SVHN & Average \\
\midrule
Individual
& 76.61 & 67.34 & 98.19 & 98.29 & 99.15
& 93.97 & 72.49 & 96.50 & 87.82 \\
Zeroshot
& 59.49 & 44.15 & 44.30 & 32.27 & 47.94
& 60.25 & 63.21 & 31.42 & 47.88 \\
\midrule
Task Arithmetic
& 59.82 & 44.31 & 46.52 & 34.71 & 63.43
& 65.78 & 62.61 & 45.25 & 52.80 \\
KnOTS-TIES
& 61.39 & 44.79 & 48.26 & 43.42 & 71.24
& 65.49 & 63.48 & 49.36 & 55.93 \\
WUDI-Merging
& 60.89 & 45.64 & 51.82 & 39.90 & 66.96
& 67.40 & 63.32 & 46.12 & 55.25 \\
TSV-M
& 62.66 & 46.54 & 55.44 & 46.88 & 75.86
& 69.37 & 63.84 & 50.66 & 58.91 \\
Iso-CTS
& 60.72 & \textbf{52.34} & \textbf{64.26}
& 52.31 & 82.80 & 72.87 & 63.68 & 55.10 & 63.01 \\
DC-Merge
& \underline{62.93} & \underline{50.00} & \underline{61.15}
& \underline{57.27} & \underline{84.79} & \underline{75.29}
& \underline{64.98} & \underline{56.93} & \underline{64.17} \\
\midrule
Ours
& \textbf{63.06} & 49.57 & 57.70
& \textbf{59.07} & \textbf{90.25} & \textbf{75.35}
& \textbf{64.99} & \textbf{60.76} & \textbf{65.09} \\
\bottomrule
\end{tabular}
\end{table*}

\begin{table*}[t!]
\centering
\caption{Task-wise absolute accuracy (\%) result on ViT-L/14 with eight tasks. Bold and underlined values indicate the best and second-best results among merging methods, respectively.}
\label{tab:vitl14_8task}
\small
\setlength{\tabcolsep}{5pt}
\begin{tabular}{lccccccccc}
\toprule
\multirow{2}{*}{Method} & \multicolumn{9}{c}{Datasets} \\
\cmidrule(lr){2-10}
& Cars & DTD & EuroSAT & GTSRB & MNIST
& RESISC45 & SUN397 & SVHN & Average \\
\midrule
Individual     
& 89.18 & 77.93 & 98.44 & 99.11 & 99.28 & 96.95 & 80.49 & 97.53 & 92.36 \\
Zeroshot       
& 77.94 & 55.64 & 64.68 & 50.68 & 76.16 & 71.33 & 68.34 & 58.58 & 65.42 \\
\midrule
Task Arithmetic 
& 79.01 & 57.39 & 66.07 & 55.72 & 80.15 & 74.25 & 68.90 & 64.85 & 68.29 \\
KnOTS-TIES      
& 81.39 & 60.53 & 71.22 & 65.98 & 89.48 & 79.48 & 69.41 & 71.36 & 73.61 \\
WUDI-Merging    
& 79.62 & 58.19 & 66.56 & 57.26 & 85.03 & 76.51 & 68.59 & 66.49 & 69.78 \\
TSV-M           
& 82.53 & 62.61 & 75.74 & 75.12 & 88.74 & 82.52 & 70.32 & 74.61 & 76.52 \\
Iso-CTS         
& 81.74 & 67.34 & \underline{84.56} & 88.03 & 96.96 & 86.44 & 69.53 & 78.50 & 81.64 \\
DC-Merge        
& \underline{83.17} & \textbf{68.35} & \textbf{84.78} & \textbf{88.48} & \underline{97.06} & \underline{86.84} & \textbf{71.78} & \underline{80.45} & \underline{82.61} \\
\midrule
Ours            
& \textbf{84.27} & \underline{67.61} & 84.07 & \underline{88.28} & \textbf{97.65} & \textbf{87.92} & \underline{71.39} & \textbf{82.12} & \textbf{82.91} \\
\bottomrule
\end{tabular}
\end{table*}

These lower bounds are tight at the previous iterate. During the surrogate optimization, the consensus quantities $M$, $\mathbf m_u$, and $\mathbf m_v$ remain fixed, making their squared-norm terms constant. Removing these constants and the common positive factor $T$ does not affect the surrogate maximizers, thus the resulting optimization objective is:
\begin{equation}
\resizebox{0.87\columnwidth}{!}{$
\displaystyle
\begin{aligned}\quad
&\left\langle\sum_s\widetilde{\Delta W}_s,M\right\rangle_F
+\left\langle\sum_s\widetilde U_s\boldsymbol{\sigma}_s,\mathbf m_u\right\rangle
+\left\langle\sum_s\widetilde V_s\boldsymbol{\sigma}_s,\mathbf m_v\right\rangle.
\end{aligned}
$}
\label{eq:app_mm_surrogate}
\end{equation}

This recovers the MM surrogate objective in Eq. ~\eqref{eq:mm_consensus_surrogate}. Since the consensus quantities remain fixed during the inner optimization, the surrogate objective is separable across tasks, leading to the task-specific objective in Eq.~\eqref{eq:task_consensus_objective}.

\section{Additional Experimental Details}
\subsection{Implementation Details}
\paragraph{MultiModal Model Merging.} Following MM-MergeBench~\cite{zeng2026robustmerge}, we adopt LLaVA-v1.5-7B~\cite{llava} as the base model and directly use the released task-specific LoRA checkpoints from~\cite{zeng2026robustmerge}. These checkpoints are trained by independently fine-tuning the base model on each seen task for one epoch, with LoRA modules inserted into the linear layers of the transformer blocks. For inference, we use the same evaluation data and instruction templates as MM-MergeBench, with the generation temperature set to 0. We follow its task-specific evaluation protocols and conduct all merging experiments on a single NVIDIA A6000.

\paragraph{Vision Model Merging.} Following DC-Merge~\cite{dcmerge}, we use the released task-specific LoRA checkpoints and corresponding classification heads for three CLIP architectures. The LoRA modules are added into the linear projection layers of the attention blocks. For evaluation, we adopt the same dataset splits as DC-Merge, using the fixed seed of 42 for datasets requiring random splits. All merging method experiments are conducted on a single NVIDIA RTX 3090 under the same preprocessing and evaluation protocols, with a fixed random seed of 400 as in~\cite{dcmerge}.

\subsection{Detailed Results on Vision Tasks}
As reported in ~\cref{{sec:results}}, we compare the average accuracy of different merging methods across three CLIP architectures (ViT-B/32, ViT-B/16, and ViT-L/14) under 8-, 12-, and 16-task configurations. Following~\cite{dcmerge}, we further analyze the task-wise absolute accuracy on the 8-task benchmark for ViT-B/32 and ViT-L/14.

\begin{figure}[t]
    \centering
    \includegraphics[width=\columnwidth,keepaspectratio]{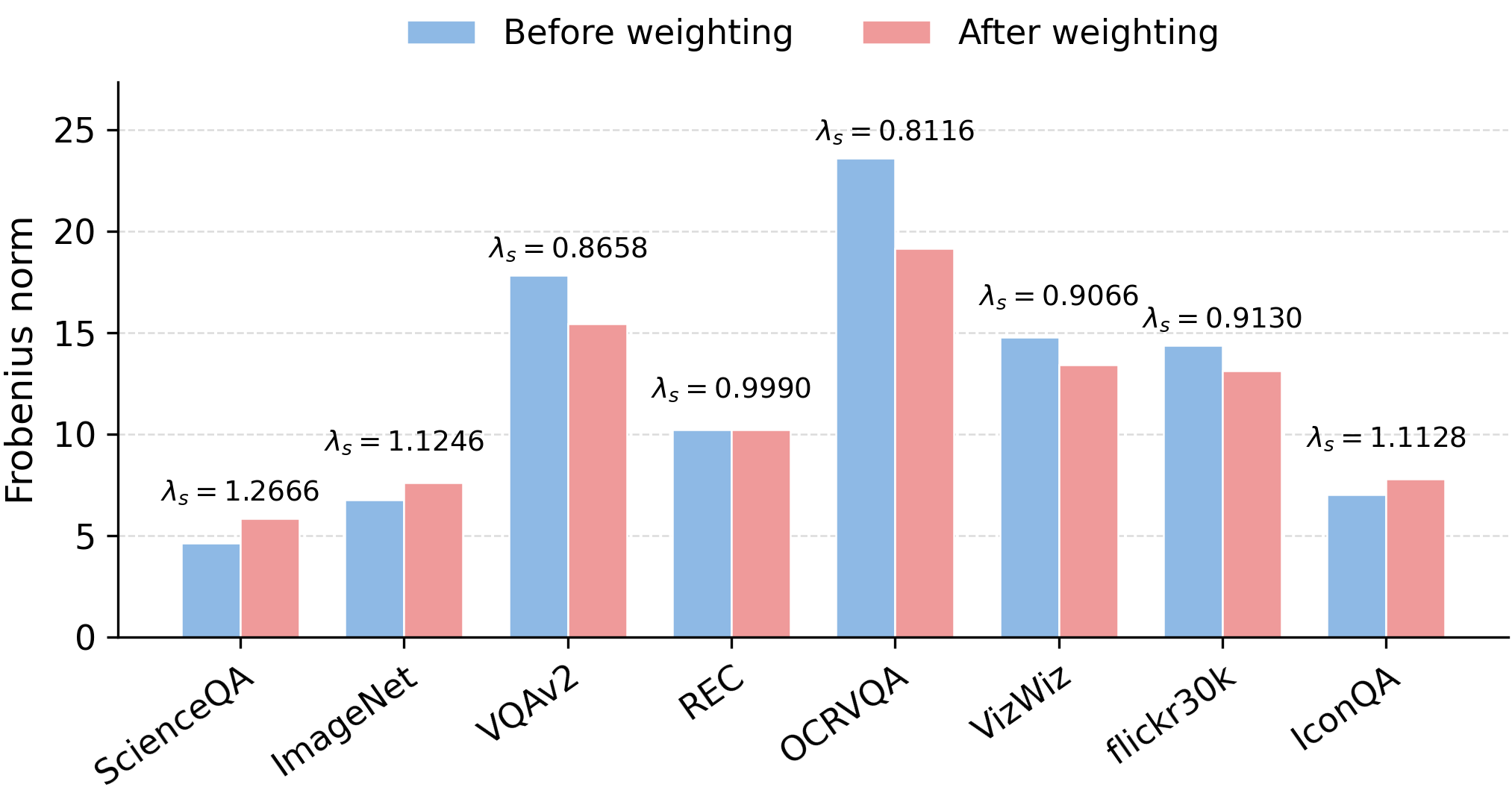}
    \vspace{-0.8cm}
    \caption{\textbf{Comparison of task vector energies.} Energies of the rotated task updates before and after EAW across eight seen tasks of MM-Merge-Bench~\cite{zeng2026robustmerge}. The task-specific merging coefficients $\lambda_s$ are annotated.}
    \label{fig:energy_weighting_effect}
\end{figure}

\begin{figure}[t]
    \centering
    \includegraphics[width=0.95\columnwidth,keepaspectratio]{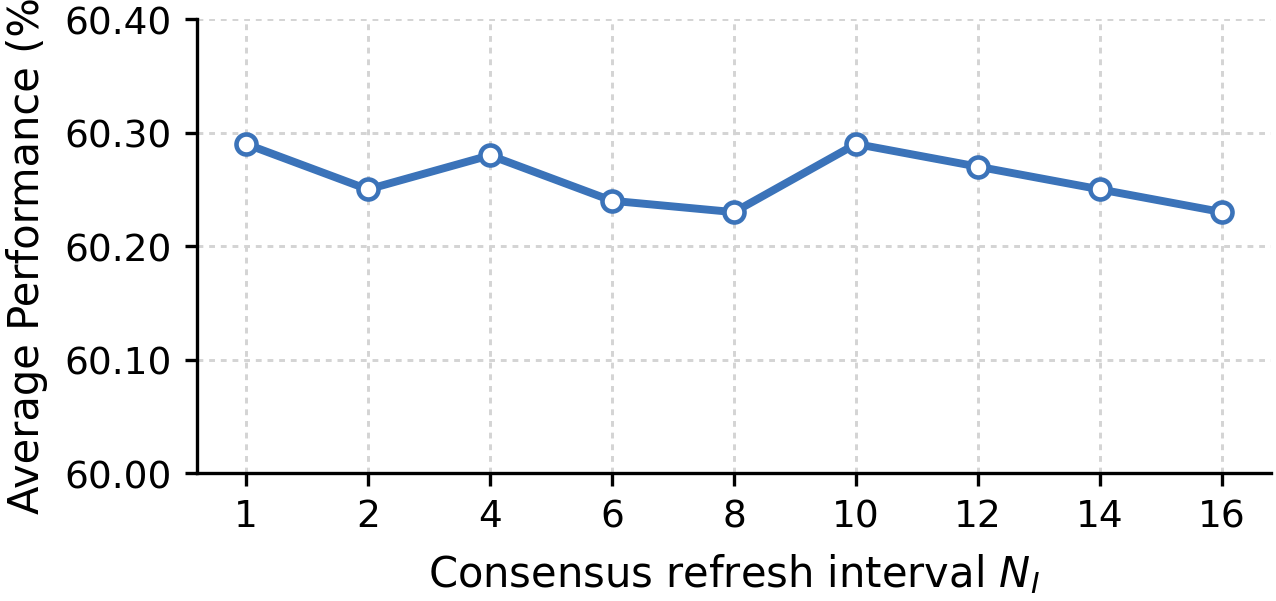}
    \vspace{-0.4cm}
    \caption{\textbf{Ablation study of the consensus refresh interval.} Average performance (\%) on MM-Merge-Bench~\cite{zeng2026robustmerge} under different values of the consensus refresh interval $N_I$.}
\label{fig:ni_ablation}
\end{figure}

\Cref{tab:vitb32_8task_per_dataset} shows that \method~achieves the state-of-the-art average accuracy on ViT-B/32, reaching 65.09\% and outperforming two most recent baselines, DC-Merge~\cite{dcmerge} and Iso-CTS~\cite{isocts} by 0.92 and 2.08 percentage points. Specifically, \method~ranks first on six of the eight tasks. The largest improvements over DC-Merge occur on MNIST, SVHN, and GTSRB, with improvements of 5.46, 3.83, and 1.80 percentage points, respectively. It also remains slightly ahead on Cars, RESISC45, and SUN397. Although \method~does not obtain the strongest individual results on DTD and EuroSAT, its gains on the other tasks yield the best overall integration of the eight task-specific capabilities for this backbone.

The results on ViT-L/14 in \cref{tab:vitl14_8task} exhibit a more balanced task-wise profile. \method~achieves the highest average accuracy of 82.91\%,
exceeding DC-Merge~\cite{dcmerge} and Iso-CTS~\cite{isocts} by 0.30 and 1.27 percentage points, respectively. It ranks first on Cars, MNIST, RESISC45, and SVHN, improving over DC-Merge by 1.10, 0.59, 1.08, and 1.67 percentage points, respectively. On the remaining four tasks, \method~ranks second on DTD, GTSRB, and SUN397, and third on EuroSAT, with performance gaps of at most 0.74 percentage points from the best results.

Overall, the task-wise results further support the average performance improvements reported in the main paper, showing that the benefits of \method~extend across multiple datasets and model architectures.

\begin{figure}[t]
    \centering
    \includegraphics[width=0.95\columnwidth,keepaspectratio]{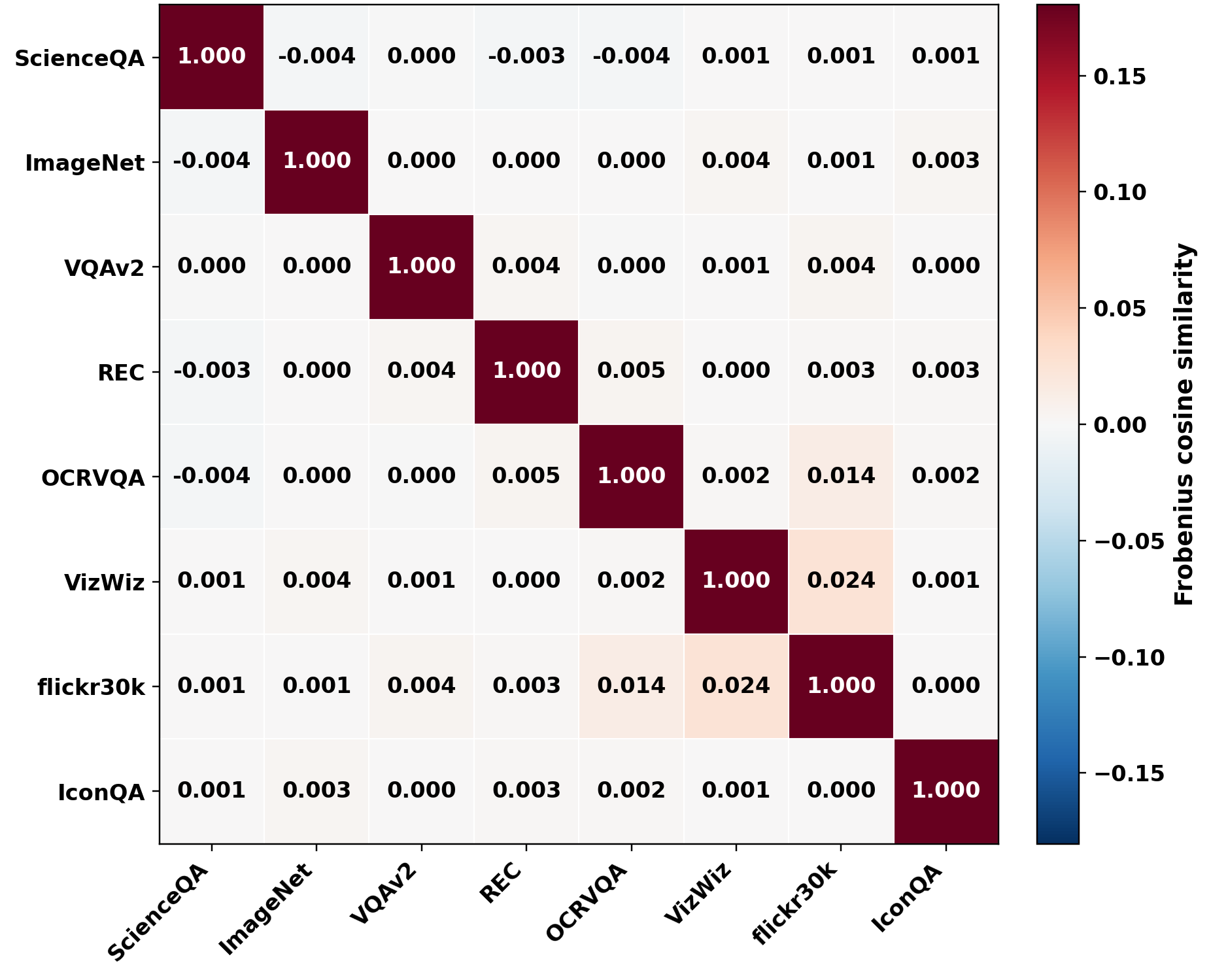}
    \vspace{-0.4cm}
    \caption{\textbf{Global similarities between eight task vectors.} Pairwise cosine similarities among eight task-specific LoRA updates from LLaVA~\cite{llava} on MM-Merge-Bench~\cite{zeng2026robustmerge}, measured at the attention value projection (\texttt{v\_proj}) of layer~0. Red and blue indicate positive and negative similarities, respectively.}
    \label{fig:globalsimilarity}
\end{figure}

\subsection{Analysis of Consensus Refresh Interval \texorpdfstring{$N_I$}{NI}}
We further investigate consensus refresh interval $N_I$, which controls the frequency of updating the global consensus representations during subspace rotation. As shown in \cref{fig:ni_ablation}, the average accuracy remains stable across different values of $N_I$, varying only slightly between 60.23\% and 60.29\%. This narrow performance range indicates that \method~is relatively insensitive to $N_I$ within the tested range. In particular, $N_I=1$ and $N_I=10$ achieve comparable performance, demonstrating that frequent consensus updates are not necessary for effective subspace coordination. We therefore set $N_I=10$ by default to maintain competitive performance while reducing the frequency of consensus updates.

\subsection{Energy-Aware Weighting Strategies}
The subspace rotation coordinates task-specific singular directions, but it preserves the singular values and energy of each task update. Consequently, task updates with disproportionately  large energies play a dominant role in model merging. Energy-aware weighting (EAW) mitigates this residual imbalance by scaling each rotated task update with the coefficient $\lambda_s$ defined in Eq.~\eqref{eq:energy_aware_merging_weight}. The coefficients are normalized to have a unit mean, i.e., $\sum_{s=1}^{T}\lambda_s=T$, allowing EAW to balance task contributions while keeping the average merging coefficient unchanged.

\begin{figure*}[t]
    \centering
    \includegraphics[width=\textwidth,keepaspectratio]{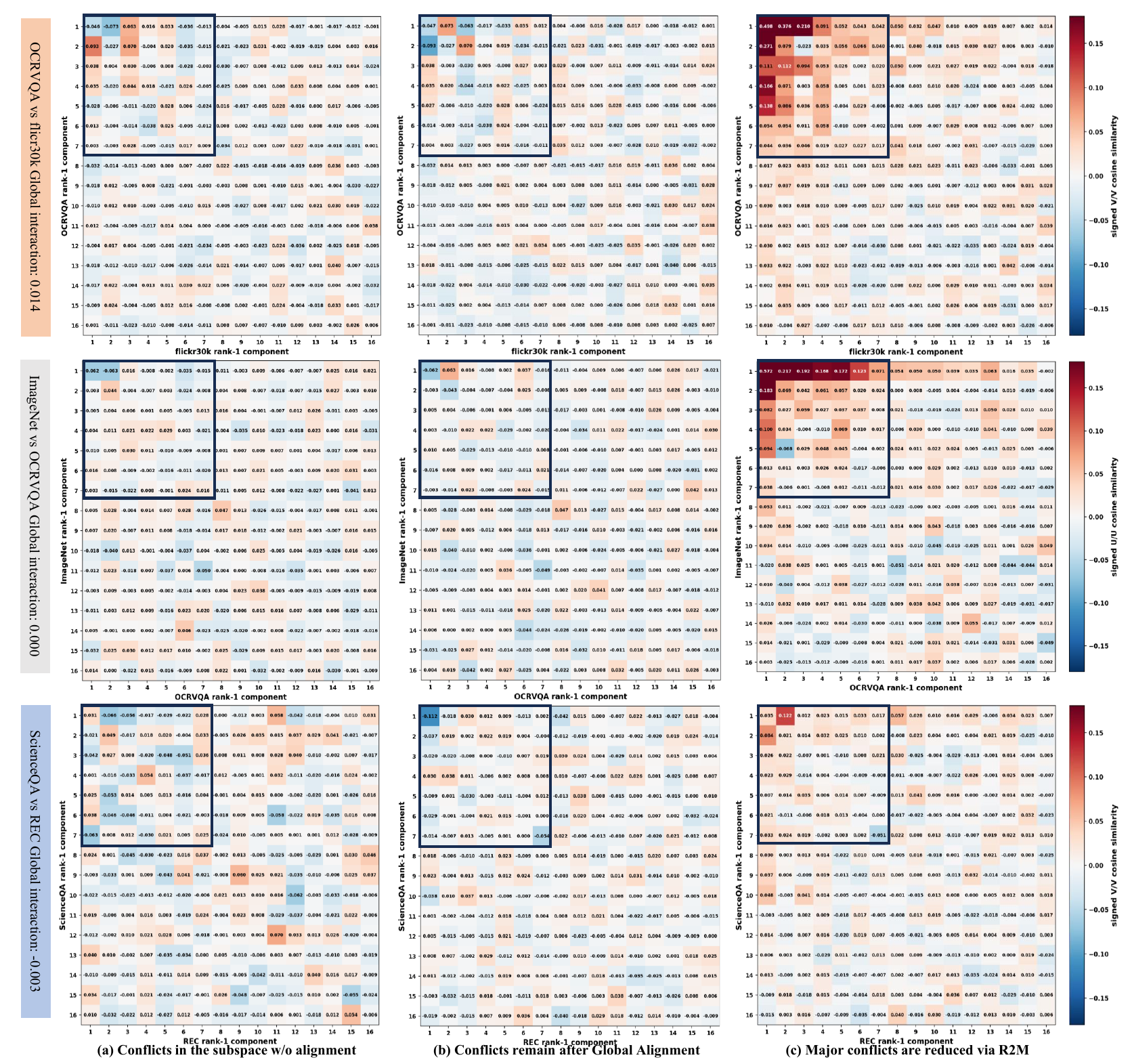}
    \vspace{-0.8cm}
    \caption{\textbf{Input subspace interactions.} Pairwise similarities between input singular directions of task-specific LoRA updates from LLaVA~\cite{llava} on MM-Merge-Bench~\cite{zeng2026robustmerge}, using the attention value projection (\texttt{v\_proj}) in layer~0. The top, middle, and bottom rows correspond to OCRVQA and Flickr30k, ImageNet and OCRVQA, and ScienceQA and REC, respectively. The three columns show the similarities (a) before alignment, (b) after global alignment, and (c) after applying \method. Red and blue indicate reinforcement and conflict, respectively. Black boxes highlight regions exhibiting pronounced changes in directional similarities across the three compared settings.}
    \label{fig:input_subspace}
\end{figure*}

To further analyze EAW, we report the task-specific merging coefficients $\lambda_s$ with $\beta=0.55$ and visualize the energy of rotated task updates before and after weighting. As shown in \cref{fig:energy_weighting_effect}, the coefficients are inversely related to the task energies before weighting. ScienceQA, ImageNet, and IconQA exhibit relatively small norms and receive coefficients greater than one, increasing their effective energies after weighting. In contrast, VQAv2, OCRVQA, VizWiz, and Flickr30k have larger energies and receive coefficients below one, reducing their energies. The energy of REC remains nearly unchanged with $\lambda_s=0.9990$. Specifically, ScienceQA receives the largest coefficient ($\lambda_s=1.2666$), increasing its energy by 26.66\%, while OCRVQA, which has the largest norm before weighting, receives the smallest ($\lambda_s=0.8116$), reducing its energy by 18.84\%. Consequently, EAW mitigates the imbalance in task-update energies while preserving the energy differences among tasks.

\section{Visualization of Subspace Interactions}
\begin{figure*}[t]
    \centering
    \includegraphics[width=\textwidth,keepaspectratio]{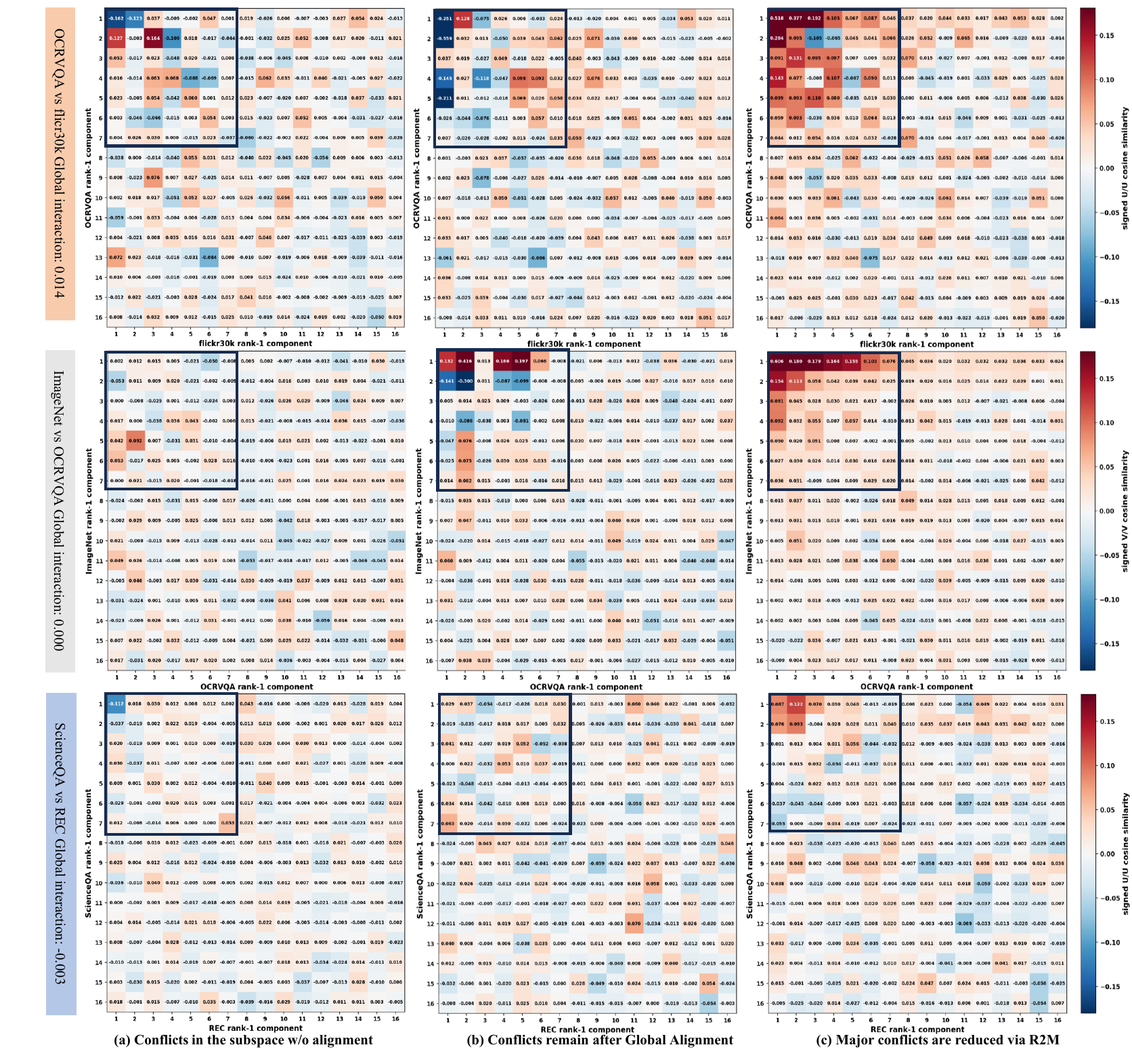}
    \vspace{-0.9cm}
    \caption{\textbf{Output subspace interactions.} We analyze task-specific LoRA updates from LLaVA~\cite{llava} on MM-Merge-Bench~\cite{zeng2026robustmerge}, using the attention value projection (\texttt{v\_proj}) in layer~0. The top, middle, and bottom rows correspond to OCRVQA and Flickr30k, ImageNet and OCRVQA, and ScienceQA and REC, respectively. The three columns show the similarities (a) before alignment, (b) after global alignment, and (c) after applying \method. Red and blue indicate reinforcement and conflict, respectively.Black boxes highlight regions exhibiting pronounced changes in directional similarities across the three compared settings.}
    \label{fig:output_subspace}
\end{figure*}
To further examine the effectiveness of subspace rotation, we extend the visualization in Fig.\cref{fig:R2Mvisual} to both input and output singular directions across different task pairs, comparing their directional similarities before alignment, after global alignment, and after applying \method. And we also visualize the global interaction between any task pairs in \cref{fig:globalsimilarity}.

As shown in \cref{fig:globalsimilarity}, the task-specific
LoRA updates for OCRVQA and Flickr30k exhibit a cosine
similarity of 0.014 at the attention value projection
(\texttt{v\_proj}) in layer~0. Despite this favorable global relationship, panel (a) in the top row of \cref{fig:input_subspace,fig:output_subspace} reveals the coexistence of reinforcement and conflict among their singular directions. 
As shown in panel (b) in the top row, although global alignment slightly mitigates certain conflicts, it also turns originally reinforcing interactions into conflicting ones. Specifically,  the similarity between the first and third singular directions changes from 0.063 to -0.063 in the input subspace, and from 0.037 to -0.075 in the output subspace. In contrast, panel (c) in the top row demonstrates that \method~mitigates subspace conflicts while enhancing reinforcing alignment in both subspaces. In particular, compared with panel (a), the similarity between the first and third input singular directions increases from 0.063 to 0.210, while the corresponding output-direction similarity increases from 0.037 to 0.192, accompanied by stronger reinforcement among the leading components. These observations illustrate that \method~further improves subspace alignment even when complete task vectors exhibit favorable global similarity. 

For ImageNet and OCRVQA, the task-specific updates show a near-zero global cosine similarity of 0.000 at the attention value projection(\texttt{v\_proj}) in layer 0. Panel (a) in the middle row of \cref{fig:input_subspace,fig:output_subspace} reveals both reinforcement and conflict among their singular directions in the input and output subspaces. After global alignment, conflicting directional relationships persist among several leading components, as shown in panel (b) in the middle row. In contrast, panel (c) in the middle row shows that \method~further strengthens reinforcing alignment in both subspaces. Specifically, the similarity between the first input singular directions increases from -0.062 to 0.572, while the corresponding output-direction similarity increases from 0.002 to 0.606. These results demonstrate that \method~effectively coordinates singular directions despite negligible global similarity.

For ScienceQA and REC, \cref{fig:globalsimilarity} shows a slightly negative global cosine similarity of -0.003 at the attention value projection (\texttt{v\_proj}) in layer 0. As illustrated in panel (a) in the bottom row of \cref{fig:input_subspace,fig:output_subspace}, reinforcement and conflict coexist among their input and output singular directions. Notably, global alignment changes the similarity
between the first input singular directions from $0.031$ to $-0.112$, turning an originally reinforcing relationship into a conflicting one, as shown in panel (b). In contrast, panel (c) in the bottom row shows that \method~improves reinforcing alignment in both subspaces. Specifically, the similarity between the first input singular directions increases from 0.031 to 0.035, while the corresponding output-direction similarity increases from -0.112 to 0.087. Although some directional conflicts remain, \method~mitigates conflicting relationships while enhancing reinforcing alignment in both subspaces. 

Overall, these observations demonstrate the effectiveness of subspace rotation across task pairs with different global similarity relationships.

\section{Computational Complexity Analysis}
We analyze the computational complexity of \method~ in the LoRA-based model merging setting. For simplicity, we consider $T$ tasks and $L$ task-update matrices per task, where each matrix $\Delta W_{s,l}\in\mathbb{R}^{n\times n}$. Let $r_0$ denote the original LoRA rank and $r$ the retained rank after SVD truncation. We denote the dimension of the concatenated subspace representation by $k=Tr$, the total number of rotation steps by $K$, and the consensus refresh interval by $I$, yielding $C=\lceil K/I\rceil$ consensus updates. Following the conventional full SVD implementation with complexity $O(n^3)$, the step-by-step computational complexity of \method~ is summarized as follows:

\begin{itemize}
    \item Reconstruct task vectors from LoRA factors, with a total complexity of $O(TLn^2r_0)$.
    \item Perform magnitude-based trimming and full SVD with top-$r$ truncation, with a total complexity of $O(TLn^2\log n+TLn^3)$.
    \item Apply exponential smoothing to the retained singular values, with a total complexity of $O(TLr)$.
    \item Construct and update the consensus subspaces via thin QR and small-matrix SVD, avoiding the construction and decomposition of full-sized dense consensus matrices, with a total complexity of $O(CL(nk^2+k^3))$.
    \item Optimize task-specific singular directions via low-rank Cayley updates, with a total complexity of $O(KTL(nkr+nr^2+r^3))$.
    \item Compute energy-aware merging coefficients from task-update norms, with a total complexity of $O(TLr)$.
    \item Reconstruct and aggregate the rotated task updates, with a total complexity of $O(TLn^2r)$.
\end{itemize}
Under the low-rank setting with $r,r_0\ll n$, $k=Tr\leq n$, and fixed $T$, $K$, and $C$, the overall complexity is dominated by full SVD, yielding $O(TLn^3)$. Therefore, \method~ maintains the same asymptotic complexity as conventional full-SVD-based merging methods, while performing subspace rotation and energy-aware weighting primarily in low-rank spaces.

\clearpage
\makeatletter
\global\@colht\textheight
\global\@colroom\textheight
\global\vsize\textheight
\makeatother
\raggedbottom

{
    \small
    \bibliographystyle{ieeenat_fullname}
    \bibliography{main}
}

\end{document}